\documentclass{article}

\usepackage[preprint]{neurips_2026}

\usepackage[utf8]{inputenc} 
\usepackage[T1]{fontenc}    
\usepackage{hyperref}       
\usepackage{url}            
\usepackage{booktabs}       
\usepackage{amsfonts}       
\usepackage{nicefrac}       
\usepackage[expansion=false]{microtype}      
\usepackage{xcolor}         
\usepackage{colortbl}       
\usepackage{enumitem}
\usepackage{amssymb,mathtools}
\usepackage{booktabs,multirow}
\usepackage{placeins}

\usepackage{graphicx}   
\usepackage{subcaption}
\usepackage{algorithm}
\usepackage{algpseudocode}
\usepackage{siunitx}    
\usepackage{pgfplots}
\pgfplotsset{compat=1.18}
\definecolor{cGen}{RGB}{78,121,167}
\definecolor{cUpd}{RGB}{242,142,43}
\definecolor{cSco}{RGB}{89,161,79}
\definecolor{cGrpo}{RGB}{55,65,81}
\definecolor{cPiSd}{RGB}{122,73,165}
\definecolor{cOpd}{RGB}{78,121,167}
\definecolor{cMopd}{RGB}{242,142,43}
\definecolor{cMophd}{RGB}{192,57,43}
\definecolor{cOphdVD}{RGB}{31,90,166}
\definecolor{cOphdD}{RGB}{44,160,137}
\definecolor{cPos}{RGB}{46,139,87}
\definecolor{cRowOurs}{RGB}{236,243,252}
\definecolor{cRowAvg}{RGB}{241,243,246}
\definecolor{tcG1}{RGB}{212,240,220}
\definecolor{tcG2}{RGB}{144,212,164}
\definecolor{tcG3}{RGB}{78,182,112}
\definecolor{tcG4}{RGB}{46,158,86}
\definecolor{tcR1}{RGB}{246,204,204}
\definecolor{tcR2}{RGB}{238,162,162}
\definecolor{tcR3}{RGB}{218,74,64}
\newcommand{\tk}[2]{{\setlength{\fboxsep}{0.7pt}\colorbox{#1}{\texttt{\vphantom{Ag}#2}}}}
\newcommand{\calloutbox}[2]{%
  \par\vspace{3pt}\noindent
  \begin{tikzpicture}
    \node[fill=cRowOurs, inner sep=5.5pt, inner xsep=7pt, text width=\dimexpr\linewidth-16.5pt\relax, font=\small, anchor=west] (box) {%
      \textbf{#1:} #2%
    };
    \fill[cOphdVD] (box.north west) rectangle ([xshift=2.5pt]box.south west);
  \end{tikzpicture}%
  \par\vspace{3pt}%
}
 
\newcommand{\resdigits}{1}
 \newcommand{\resavgsem}{1}
 \ExplSyntaxOn
 \fp_new:N    \g__res_dom_sum_fp
 \fp_new:N    \g__res_dom_se_fp
 \int_new:N   \g__res_dom_n_int
 \bool_new:N  \g__res_dom_missing_bool
 \bool_new:N  \g__res_dom_nose_bool
 \fp_new:N    \g__res_row_sum_fp
 \fp_new:N    \g__res_row_se_fp
 \int_new:N   \g__res_row_n_int
 \bool_new:N  \g__res_row_missing_bool
 \bool_new:N  \g__res_row_nose_bool
 \clist_new:N \l__res_tmp_clist
 \clist_new:N \l__res_se_clist
 \fp_new:N    \l__res_tmp_fp
 \fp_new:N    \l__res_tmpse_fp
 \cs_new_protected:Npn \__res_num:n #1
   {
     \use:x
       { \exp_not:N \num [ round-mode = places , round-precision = \resdigits ] { \fp_eval:n {#1} } }
   }
 \cs_new_protected:Npn \__res_print:nnn #1#2#3
   {
     \__res_num:n {#1}
     \bool_if:nT { ! (#3) && \int_compare_p:nNn { \resavgsem } = 1 }
       { $\,\pm\,$ \__res_num:n { sqrt(#2) } }
   }
 \cs_new_protected:Npn \__res_reset_dom:
   {
     \fp_gzero:N \g__res_dom_sum_fp
     \fp_gzero:N \g__res_dom_se_fp
     \int_gzero:N \g__res_dom_n_int
     \bool_gset_false:N \g__res_dom_missing_bool
     \bool_gset_false:N \g__res_dom_nose_bool
   }
 \cs_new_protected:Npn \__res_reset_row:
   {
     \fp_gzero:N \g__res_row_sum_fp
     \fp_gzero:N \g__res_row_se_fp
     \int_gzero:N \g__res_row_n_int
     \bool_gset_false:N \g__res_row_missing_bool
     \bool_gset_false:N \g__res_row_nose_bool
     \__res_reset_dom:
   }
 \cs_new_protected:Npn \__res_row_add:nn #1#2
   {
     \fp_gadd:Nn \g__res_row_sum_fp {#1}
     \fp_gadd:Nn \g__res_row_se_fp {#2}
     \int_gincr:N \g__res_row_n_int
   }
 \NewDocumentCommand \res { m o }
   {
     #1 \IfValueTF {#2}
       { $\,\pm\,$#2 \fp_gadd:Nn \g__res_dom_se_fp { (#2)^2 } }
       { \bool_gset_true:N \g__res_dom_nose_bool }
     \fp_gadd:Nn \g__res_dom_sum_fp {#1}
     \int_gincr:N \g__res_dom_n_int
   }
 \NewDocumentCommand \na { }
   { -- \bool_gset_true:N \g__res_dom_missing_bool }
 \NewDocumentCommand \davg { }
   {
     \bool_if:nTF { \g__res_dom_missing_bool || \int_compare_p:nNn \g__res_dom_n_int = 0 }
       { -- \bool_gset_true:N \g__res_row_missing_bool }
       {
         \fp_set:Nn \l__res_tmp_fp { \g__res_dom_sum_fp / \int_use:N \g__res_dom_n_int }
         \fp_set:Nn \l__res_tmpse_fp { \g__res_dom_se_fp / (\int_use:N \g__res_dom_n_int)^2 }
         \__res_print:nnn { \l__res_tmp_fp } { \l__res_tmpse_fp } { \g__res_dom_nose_bool }
         \bool_if:NT \g__res_dom_nose_bool { \bool_gset_true:N \g__res_row_nose_bool }
         \__res_row_add:nn { \l__res_tmp_fp } { \l__res_tmpse_fp }
       }
     \__res_reset_dom:
   }
 \NewDocumentCommand \dmean { m o }
   {
     \clist_set:Nn \l__res_tmp_clist {#1}
     \clist_if_empty:NTF \l__res_tmp_clist
       { -- \bool_gset_true:N \g__res_row_missing_bool \int_gincr:N \g__res_row_n_int }
       {
         \fp_set:Nn \l__res_tmp_fp
           { ( \clist_use:Nn \l__res_tmp_clist { + } ) / \clist_count:N \l__res_tmp_clist }
         \IfValueTF {#2}
           {
             \clist_set:Nn \l__res_se_clist {#2}
             \fp_set:Nn \l__res_tmpse_fp
               { ( 0 \clist_map_function:NN \l__res_se_clist \__res_sq:n ) / (\clist_count:N \l__res_tmp_clist)^2 }
             \__res_print:nnn { \l__res_tmp_fp } { \l__res_tmpse_fp } { \c_false_bool }
           }
           {
             \fp_zero:N \l__res_tmpse_fp
             \bool_gset_true:N \g__res_row_nose_bool
             \__res_num:n { \l__res_tmp_fp }
           }
         \__res_row_add:nn { \l__res_tmp_fp } { \l__res_tmpse_fp }
       }
   }
 \cs_new:Npn \__res_sq:n #1 { + (#1)^2 }
 \NewDocumentCommand \ravg { }
   {
     \bool_if:nTF { \g__res_row_missing_bool || \int_compare_p:nNn \g__res_row_n_int = 0 }
       { -- }
       {
         \__res_print:nnn
           { \g__res_row_sum_fp / \int_use:N \g__res_row_n_int }
           { \g__res_row_se_fp / (\int_use:N \g__res_row_n_int)^2 }
           { \g__res_row_nose_bool }
       }
     \__res_reset_row:
   }
 \newcommand{\resratiodigits}{2}
\fp_new:N   \g__res_last_sum_fp
\bool_new:N \g__res_last_missing_bool
\fp_new:N   \g__res_base_fp
\NewDocumentCommand \dsum { }
  {
    \bool_if:nTF { \g__res_dom_missing_bool || \int_compare_p:nNn \g__res_dom_n_int = 0 }
      { -- \bool_gset_true:N \g__res_last_missing_bool }
      {
        \__res_num:n { \g__res_dom_sum_fp }
        \fp_gset_eq:NN \g__res_last_sum_fp \g__res_dom_sum_fp
        \bool_gset_false:N \g__res_last_missing_bool
      }
    \__res_reset_row:
  }
\NewDocumentCommand \gratio { }
  {
    \bool_if:nTF { \g__res_last_missing_bool || \fp_compare_p:nNn \g__res_base_fp = 0 }
      { -- }
      {
        \use:x { \exp_not:N \num [ round-mode = places , round-precision = \resratiodigits ]
          { \fp_eval:n { \g__res_last_sum_fp / \g__res_base_fp } } } $\times$
      }
  }
\NewDocumentCommand \gbase { }
  {
    \bool_if:NTF \g__res_last_missing_bool
      { \fp_gzero:N \g__res_base_fp }
      { \fp_gset_eq:NN \g__res_base_fp \g__res_last_sum_fp }
    \gratio
  }
 \fp_new:N    \g__res_tbase_fp
 \clist_new:N \l__res_time_clist
 \cs_new_protected:Npn \__res_ratio:n #1
   { \use:x { \exp_not:N \num [ round-mode = places , round-precision = \resratiodigits ] { \fp_eval:n {#1} } } $\times$ }
 \NewDocumentCommand \tbase { m }
   {
     \clist_set:Nn \l__res_time_clist {#1}
     \fp_gset:Nn \g__res_tbase_fp { \clist_use:Nn \l__res_time_clist { + } }
     \__res_ratio:n { 1 }
     \__res_reset_row:
   }
 \NewDocumentCommand \tratio { m }
   {
     \clist_set:Nn \l__res_time_clist {#1}
     \bool_if:nTF { \clist_if_empty_p:N \l__res_time_clist || \fp_compare_p:nNn \g__res_tbase_fp = 0 }
       { -- }
       { \__res_ratio:n { ( \clist_use:Nn \l__res_time_clist { + } ) / \g__res_tbase_fp } }
     \__res_reset_row:
   }
 \ExplSyntaxOff

\title{Off-Policy Hindsight Distillation}

\author{%
  \bfseries
  Sarthak Harne\hspace{0.8em}
  Yash Pandya\hspace{0.8em}
  Akshay Nambi\thanks{Corresponding author: \texttt{akshayn@microsoft.com}} \\[2pt]
  Microsoft Research \\
}

\begin{document}

\maketitle
\enlargethispage{0.8\baselineskip}
\vspace{-14pt}

\begin{abstract}
Reinforcement learning with outcome rewards, as in GRPO, assigns the same scalar reward to every token in a trajectory, which gives a sparse and increasingly weak learning signal on long, multi-turn agentic tasks. On-policy distillation (OPD) supplies a dense, per-token signal from a teacher's log-probabilities. However, it requires a teacher trained in a separate run and a second set of student rollouts, roughly doubling training cost. We propose Off-Policy Hindsight Distillation (OPHD), which obtains a dense signal within a single GRPO run. A teacher trains with GRPO as usual, while the student generates no rollouts of its own and instead replays the teacher's batches in order, with importance weighting to correct for the off-policy data. At fixed intervals, the teacher checkpoint is frozen as a look-ahead teacher that has already trained on the batches the student replays. This teacher scores every token with a bounded, normalized advantage that can train the student on its own or shape the verifiable task reward without reversing its sign. We extend the method to multiple domains (MOPHD), with one online teacher per domain. On Qwen3-8B across instruction following, search QA, and $\tau^2$-bench, MOPHD improves mean accuracy by $+3.2$ points ($9\%$ relative) over GRPO and $+2.0$ points ($5\%$ relative) over multi-teacher OPD, at $1.15\times$ GRPO's training time versus $1.99\times$ for MOPD. With a single teacher, verifier-shaped OPHD improves $\tau^2$-bench multi-turn tool use by $+8.5$ points ($28\%$ relative) over GRPO in mixed-domain training at $1.19\times$ its cost, and by $+5.5$ points ($16\%$ relative) in single-domain training at $1.24\times$ its cost. \textbf{OPHD is a drop-in replacement for GRPO that requires no pre-trained teacher to get dense rewards.}
\end{abstract}
\vspace{-12pt}
\section{Introduction}
\vspace{-4pt}
Reinforcement learning (RL) post-training has driven much of the recent progress in large language models (LLMs), turning pretrained models into chat assistants, reasoners, and tool-using agents. Proximal Policy Optimization (PPO) \citep{ppo2017} anchored early RL post-training and was central to making chat assistants like InstructGPT and ChatGPT (GPT-3.5) work \citep{instructgpt2022,hhrlhf2022}, helping launch the current wave of AI. PPO works well, but training a strong value model is difficult and keeping it active alongside the policy adds heavy compute and memory overhead.

As LLMs shifted toward agents judged on objective outcomes rather than human preferences, Reinforcement Learning with Verifiable Rewards (RLVR) \citep{lambert2025tulu3} with critic-free Group Relative Policy Optimization (GRPO) \citep{grpo2024,deepseekr1} became the default choice. As models saturated easier benchmarks across math, coding, and tool use, tasks had to grow harder so binary-reward groups still contained both successes and failures \citep{dapo2025}. On longer reasoning chains and multi-turn trajectories, however, GRPO suffers from reward sparsity: assigning one flat outcome scalar to every token reinforces wrong detours in a rollout that later recovers and penalizes sound early steps in one that fails near the end. Reward sparsity pushed the field toward denser feedback, starting with process reward models \citep{lightman2023}, which proved hard to annotate and prone to reward hacking \citep{deepseekr1,zhang2025prm}.

\newpage
On-Policy Distillation (OPD) \citep{OPD2024} instead uses a specialized teacher to score every student token via log-probability differences, while privileged-information (PI) self-distillation \citep{sdpo,opsd} conditions a copy of the model on hints or reference solutions. However, context mismatch in PI methods biases token-level credit and breaks down on harder, multi-turn tasks \citep{methodsbetteragentsreality2026,privilegedbutbiased2026}. For extra-long horizons, recent frontier releases have even returned to critic-based PPO \citep{glm52} and generative reward models \citep{kimik3,deepseekv4}.
\enlargethispage{0.8\baselineskip}

\begin{figure}[t]
    \centering
    \includegraphics[width=0.92\linewidth]{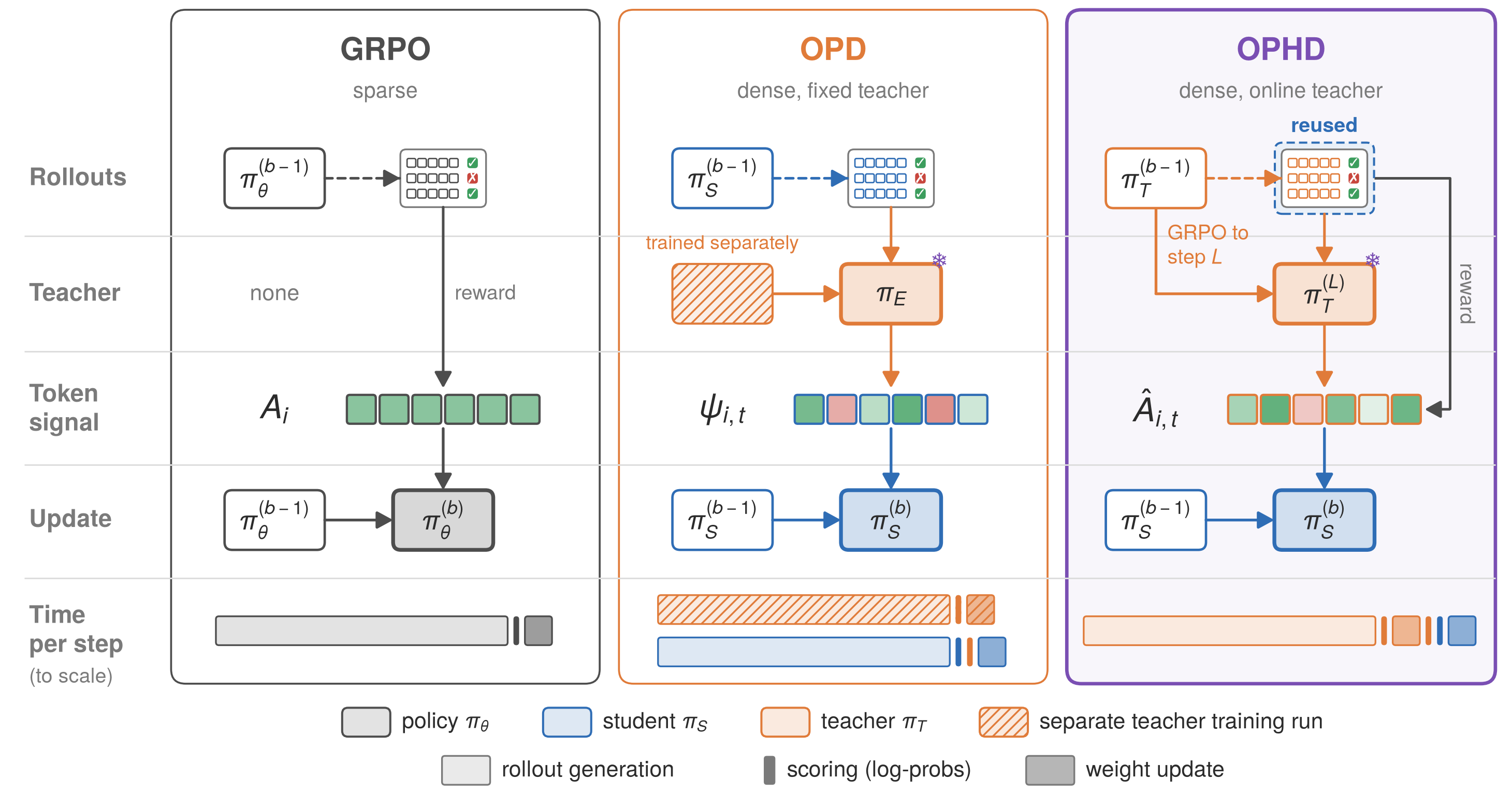}
    \vspace{-6pt}
    \caption{Comparison of GRPO, OPD, and OPHD. GRPO assigns one scalar outcome advantage $A_i$ to all tokens in a rollout. OPD scores fresh student rollouts with a separately trained teacher $\pi_E$, incurring separate teacher-training time (hatched bar) on top of student generation. OPHD reuses the online GRPO teacher's rollouts in order and scores them with the look-ahead checkpoint $\pi_T^{(L)}$.}
    \label{fig:method-comparison}
    \vspace{-4pt}
\end{figure}

\vspace{-5pt}
Each current on-policy option falls short somewhere:
\begin{itemize}[nosep, leftmargin=*]
    \item \textbf{GRPO-like RLVR:} Reward sparsity; one scalar outcome gives weak token-level credit.
    \item \textbf{PI-based SD:} Context mismatch between teacher and student biases the token-level signal.
    \item \textbf{OPD / MOPD:} Strong dense signal, but requires training and serving separate teacher(s).
    \item \textbf{PPO:} Strong dense credit assignment, but requires training and storing a value model.
\end{itemize}
\vspace{-5pt}

When training across multiple domains, Multi-Teacher On-Policy Distillation (MOPD) \citep{mimo2026,mopd2026} trains one specialist teacher per domain with GRPO and distills them back into the same starting model, beating mixed-domain GRPO on the exact same tasks. This shows that dense rewards provide a real lift even when the inputs and environment are identical to GRPO. We build on this lift, pushing accuracy further while making training much more efficient. We view what a model learns on a task through GRPO updates as a form of \emph{hindsight}: privileged knowledge about what works and what does not for that task. Similar to privileged information, this hindsight guides token-level credit assignment, but because teacher and student condition on the exact same input prefix without hints or reference solutions, it avoids the context mismatch that hurts PI self-distillation \citep{privilegedbutbiased2026}. We further improve on this lift by replacing standard OPD's raw, unbounded log-probability differences with a clipped, normalized token score, which the student can use on its own or combine with the GRPO outcome advantage to shape per-token credit without reversing the verifiable outcome sign.

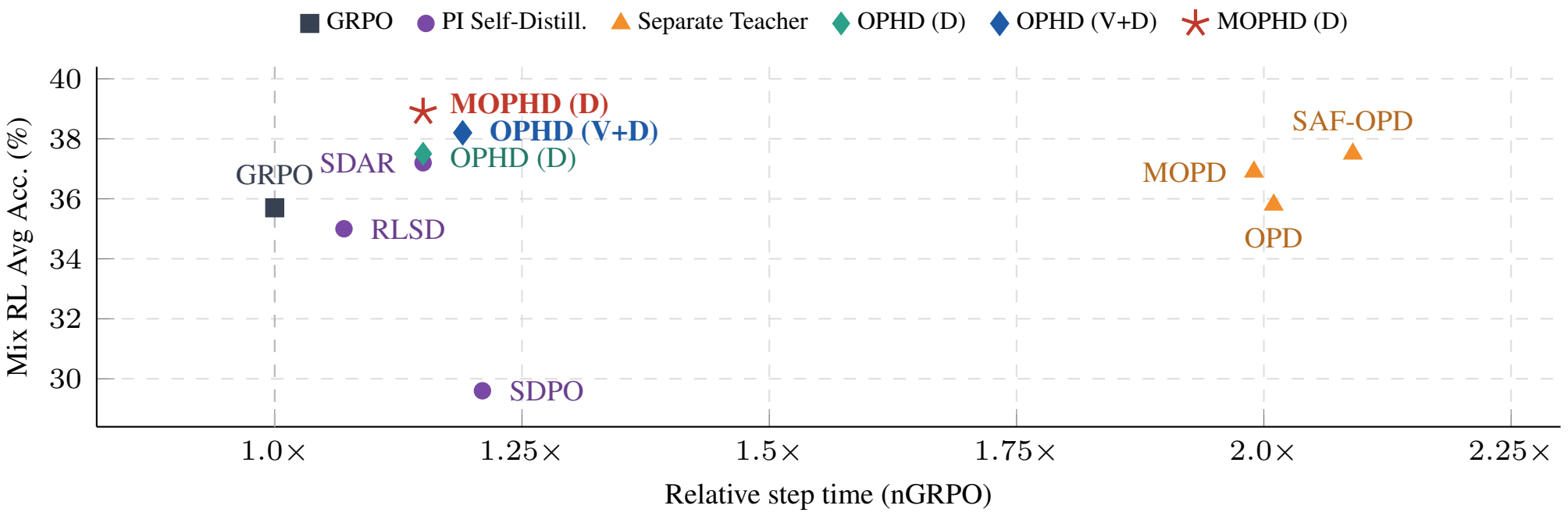
\begin{figure}[t]
  \centering
  \begin{tikzpicture}
    \begin{axis}[
      scale only axis, width=12.4cm, height=3.05cm,
      xmin=0.82, xmax=2.30, ymin=28.4, ymax=40.4,
      xtick={1.0,1.25,1.5,1.75,2.0,2.25},
      xticklabels={$1.0\times$,$1.25\times$,$1.5\times$,$1.75\times$,$2.0\times$,$2.25\times$},
      ytick={30,32,34,36,38,40},
      xlabel={Relative step time (nGRPO)},
      ylabel={Mix RL Avg Acc.\ (\%)},
      xlabel style={font=\scriptsize, yshift=2pt},
      ylabel style={font=\scriptsize, yshift=-3pt},
      tick label style={font=\scriptsize},
      axis lines*=left, grid=both, grid style={dashed, gray!25},
      clip=false,
      legend style={
        at={(0.5,1.04)}, anchor=south,
        legend columns=6, draw=none, fill=none,
        font=\tiny,
        /tikz/every even column/.append style={column sep=4pt}
      },
    ]
      \draw[dashed, gray!55, thin] (axis cs:1.0,28.4) -- (axis cs:1.0,40.4);
      \addplot[only marks, mark=square*, mark size=2.1pt, color=cGrpo] coordinates {(1.00,35.7)};
      \addplot[only marks, mark=*, mark size=1.9pt, color=cPiSd] coordinates {(1.21,29.6) (1.07,35.0) (1.15,37.2)};
      \addplot[only marks, mark=triangle*, mark size=2.4pt, color=cMopd] coordinates {(2.01,35.8) (1.99,36.9) (2.09,37.5)};
      \addplot[only marks, mark=diamond*, mark size=2.6pt, color=cOphdD] coordinates {(1.15,37.5)};
      \addplot[only marks, mark=diamond*, mark size=2.8pt, color=cOphdVD] coordinates {(1.19,38.2)};
      \addplot[only marks, mark=star, mark size=3.4pt, thick, color=cMophd] coordinates {(1.15,38.9)};
      \legend{GRPO, PI Self-Distill., Separate Teacher, OPHD (D), OPHD (V+D), MOPHD (D)}
      \node[font=\scriptsize, anchor=west, xshift=3pt, yshift=1.5pt, color=cMophd] at (axis cs:1.15,38.9) {\textbf{MOPHD (D)}};
      \node[font=\scriptsize, anchor=west, xshift=3pt, color=cOphdVD] at (axis cs:1.19,38.2) {\textbf{OPHD (V+D)}};
      \node[font=\scriptsize, anchor=west, xshift=3pt, yshift=-1.5pt, color=cOphdD!75!black] at (axis cs:1.15,37.5) {OPHD (D)};
      \node[font=\scriptsize, anchor=east, xshift=-3pt, color=cPiSd!85!black] at (axis cs:1.15,37.2) {SDAR};
      \node[font=\scriptsize, anchor=south, yshift=2pt, color=cGrpo] at (axis cs:1.00,35.7) {GRPO};
      \node[font=\scriptsize, anchor=west, xshift=3pt, color=cPiSd!85!black] at (axis cs:1.07,35.0) {RLSD};
      \node[font=\scriptsize, anchor=west, xshift=3pt, color=cPiSd!85!black] at (axis cs:1.21,29.6) {SDPO};
      \node[font=\scriptsize, anchor=south, yshift=2pt, color=cMopd!75!black] at (axis cs:2.09,37.5) {SAF-OPD};
      \node[font=\scriptsize, anchor=east, xshift=-3pt, color=cMopd!75!black] at (axis cs:1.99,36.9) {MOPD};
      \node[font=\scriptsize, anchor=north, yshift=-2pt, color=cMopd!75!black] at (axis cs:2.01,35.8) {OPD};
    \end{axis}
  \end{tikzpicture}
  \vspace{-5pt}
  \caption{Mixed-domain RL accuracy vs.\ relative step time (nGRPO; higher and further left is better). OPHD and MOPHD achieve the highest accuracy near GRPO ($1.0\times$), while separate-teacher methods cluster around $2.0\times$ (Table~\ref{tab:mix-rl-results}).}
  \label{fig:hero-pareto}
  \vspace{4pt}
\end{figure}

To sharpen this hindsight signal and make training much faster, we introduce \textbf{Off-Policy Hindsight Distillation (OPHD)}. As shown in Figure~\ref{fig:method-comparison}, an online teacher trains ahead with GRPO for a short window of steps while buffering its batches. The student generates no rollouts of its own; it replays those teacher batches in order, using importance weighting against the generating teacher to correct for the off-policy shift. At the end of the window, the frozen look-ahead teacher scores every replayed token. This improves the hindsight knowledge the teacher has because it learned from these exact trajectories, while skipping student rollout generation keeps step time close to GRPO rather than roughly doubling it as in OPD and MOPD (Figure~\ref{fig:hero-pareto}, Table~\ref{tab:mix-rl-results}).

\newpage
\enlargethispage{0.8\baselineskip}

\begin{figure}[t]
    \centering
    \includegraphics[width=0.90\linewidth]{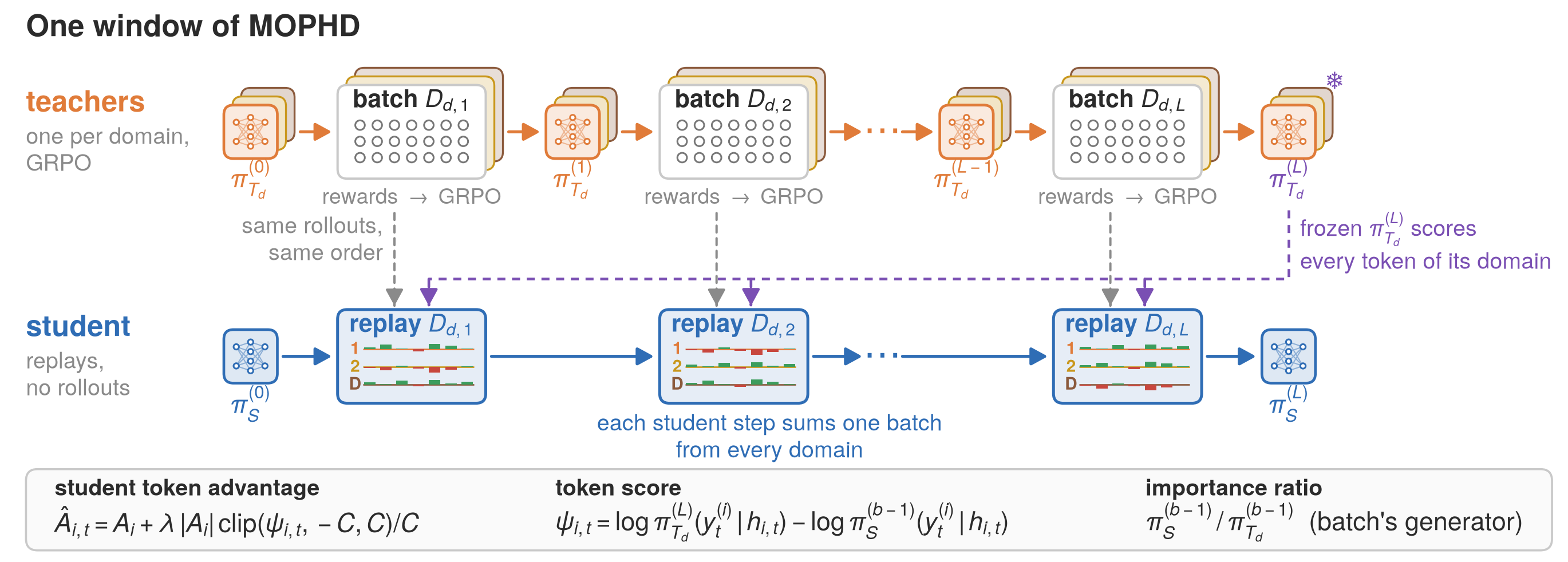}
    \vspace{-4pt}
    \caption{One look-ahead window of MOPHD. Domain-pure teachers train ahead with GRPO on their own domains and freeze at step $L$ to score their trajectories, while the student replays each domain's batches in order and accumulates gradients across all domains with no student rollouts.}
    \label{fig:mophd-hero}
    \vspace{-2pt}
\end{figure}

A key design choice in OPHD is the \emph{look-ahead window}: how many GRPO steps the teacher trains ahead before freezing its checkpoint to score the buffered trajectories. Updating after every single step can give noisier token-level targets from limited data, whereas waiting for a fully trained final teacher can let lessons from earlier trajectories drift on some domains while reintroducing a separate teacher-training run. An intermediate buffered look-ahead offers a practical balance, aggregating enough updates to stabilize the teacher's token estimates while keeping its hindsight close to the batches the student replays.

For multi-domain training, we extend this to \textbf{Multi-Teacher OPHD (MOPHD)} (Figure~\ref{fig:mophd-hero}), which runs one online GRPO teacher per domain on domain-pure batches and accumulates the student's replayed updates across all domains without generating extra student rollouts. Because OPHD and MOPHD need no pre-trained teacher, value model, or extra data, they drop directly into existing RLVR pipelines and can even replay suitably logged GRPO runs without regenerating trajectories.

Finally, rather than testing on non-thinking instruct checkpoints or already-saturated single-turn math and QA benchmarks \citep{sdpo,opsd,feng2024sciknoweval}, we evaluate strictly in thinking mode on realistic, high-headroom post-training workloads where long reasoning traces expose sparse-reward and PI failures. On Qwen3-8B, we test both single-domain and mixed-domain RL across instruction following, multi-turn search QA, and interactive tool calling ($\tau^2$-bench), reporting $\mathrm{mean}@4$ accuracy against seven baselines alongside full wall-clock timing. Verifier-shaped OPHD achieves the highest domain average across all three single-domain runs ($1.19\times$ to $1.24\times$ GRPO step time vs.\ $2.02\times$ to $2.10\times$ for OPD), while distillation-only MOPHD achieves the highest mixed-domain accuracy ($38.9\%$ vs.\ $35.7\%$ GRPO and $36.9\%$ MOPD) at $1.15\times$ step time vs.\ $1.99\times$ for MOPD (Figure~\ref{fig:hero-pareto}).

\newpage
\enlargethispage{0.6\baselineskip}
Our main contributions are as follows:
\begin{itemize}[nosep, leftmargin=*]
    \item \textbf{OPHD and MOPHD.} We introduce a self-distillation method that converts sparse GRPO outcomes into dense per-token supervision via buffered look-ahead teacher replay with off-policy importance weighting, without requiring a pre-trained teacher, along with a multi-teacher extension (MOPHD) using one online teacher per domain and gradient-accumulated student updates.
    \item \textbf{A bounded token score and sign-preserving outcome shaping.} We replace unbounded raw log-probability differences with a clipped, normalized token score and distinguish using it alone from combining it with the GRPO outcome advantage so token credit is reweighted without reversing the verifiable outcome sign. With a fixed teacher, the bounded score alone improves over standard OPD by $+1.4$ points on instruction following and $+1.8$ points on search QA (with $-0.8$ points on tool calling).
    \item \textbf{Realistic multi-domain, multi-horizon evaluation.} We benchmark seven baselines in total on Qwen3-8B across single-domain and mixed-domain training spanning instruction following, multi-turn search QA, and interactive tool calling ($\tau^2$-bench), alongside per-step timing breakdowns.
\end{itemize}

\FloatBarrier
\vspace{-8pt}
\section{Related Work}
\vspace{-5pt}

\paragraph{Credit assignment in outcome-based RL.}
Critic-free policy optimization methods remove PPO's value network \citep{ppo2017} by normalizing outcome rewards across sampled trajectories, including RLOO \citep{ahmadian2024rloo}, GRPO \citep{grpo2024,deepseekr1}, DAPO \citep{dapo2025}, Dr.\ GRPO \citep{drgrpo2025}, and sequence-level GSPO \citep{zheng2025gspo}, though all broadcast one scalar advantage across every token in a response. To provide finer credit assignment, process reward models (PRMs) score intermediate steps using human or Monte Carlo supervision \citep{lightman2023,wang2024mathshepherd,zhang2025prm}, PRIME derives implicit process rewards from outcome labels via a concurrently trained reward model \citep{cui2025prime}, and VinePPO replaces the learned critic with Monte Carlo rollouts from intermediate states \citep{kazemnejad2025vineppo}. OPHD differs from all of these: it requires no separate value network, no explicit or implicit process reward model, and no extra branching rollouts, instead reading per-token credit directly from a look-ahead GRPO checkpoint trained on the same batches.

\vspace{-5pt}
\paragraph{Distillation and multi-domain capability integration.}
Moving beyond offline sequence-level distillation \citep{kim2016seqkd}, on-policy distillation (OPD) eliminates exposure bias by scoring student-generated rollouts with a teacher's log-probabilities \citep{gu2026minillm,OPD2024}, while DistiLLM pairs a skew-KL objective with an adaptive off-policy replay buffer over student outputs \citep{distillm2024}. For combining multiple RL-trained specialists into one model, weight-space approaches such as Task Arithmetic \citep{ilharco2023task} and TIES-Merging \citep{yadav2023ties} often suffer from cross-domain interference, motivating policy-space Multi-Teacher OPD (MOPD) \citep{mimo2026,mopd2026,deepseekv4} and hybrid advantage-fusion methods like SAF-OPD \citep{safopd}, which combines GRPO with multi-stage sparsified and annealed OPD advantages. Unlike OPD, MOPD, and SAF-OPD, OPHD and MOPHD train their teacher(s) online with GRPO rather than requiring pre-trained experts, eliminate separate student rollout generation via replay, and replace multi-stage advantage scheduling with a single-parameter bounded token score and sign-preserving outcome shaping.

\vspace{-5pt}
\paragraph{Self-improvement and privileged-information self-distillation.}
Iterative self-training methods such as STaR \citep{zelikman2022star} and ReST$^{\text{EM}}$ \citep{singh2024restem} bootstrap reasoning by fine-tuning on filtered correct trajectories, while SPIN \citep{chen2024spin} contrasts the current policy against earlier checkpoints in a self-play loop. Privileged-information (PI) self-distillation instead generates dense token targets by conditioning a copy of the same model on environment feedback (SDPO \citep{sdpo}), reference solutions (OPSD \citep{opsd}, RLSD \citep{rlsd}), or retrieved agent skills (SDAR \citep{sdar}); RLSD further anchors update directions to outcome rewards while using the PI teacher only for update magnitudes. Recent analyses, however, document that prompt asymmetry between teacher and student induces PI bias, epistemic suppression, and context mismatch \citep{reasoning_degrades,doessdimprovereasoning2026,privilegedlikelihoodautomaticallyvalue2026,privilegedbutbiased2026,methodsbetteragentsreality2026}. In contrast to STaR/ReST$^{\text{EM}}$ and SPIN, OPHD extracts dense token-level signals from a \emph{future} GRPO checkpoint across both positive and negative trajectories; in contrast to PI self-distillation, teacher and student always condition on the exact same prefix with no reference solutions or skill libraries.

\newpage
\paragraph{Off-policy replay, trajectory recycling, and hindsight.}
Classical Hindsight Experience Replay \citep{andrychowicz2018her} relabels failed episodes with achieved goals, while off-policy LLM RL methods such as TOPR \citep{roux2025topr} and asynchronous systems like AReaL \citep{tau2areal} reuse stale trajectories via truncated or clipped importance weights. Closest to our rollout-reuse mechanism are two recent trajectory-recycling methods. REGEN \citep{chen2026regen} recycles replay buffers from per-domain specialist RL into offline RL with trajectory-level normalized advantages and truncated importance sampling to match MOPD without teachers. Concurrent work by \citet{sheng2026replay} replays archived RL rollout batches chronologically from the same base checkpoint, showing that naive offline policy-gradient replay collapses from baseline-amplified drift whereas unweighted maximum likelihood replay closely recovers online RL. Both target matching or recovering specialist RL using sparse outcomes or unweighted imitation. OPHD and MOPHD instead pair chronological importance-weighted replay with dense per-token hindsight from a buffered look-ahead teacher trained on those exact batches, stabilizing off-policy replay while surpassing both online GRPO and MOPD.

\vspace{-6pt}
\section{Method}
\vspace{-4pt}
\enlargethispage{0.8\baselineskip}

Off-Policy Hindsight Distillation (OPHD) turns a standard GRPO training loop into a source of dense per-token supervision without requiring a pre-trained teacher or a second set of rollouts. Starting from the same initial checkpoint, training proceeds in repeating windows of $L$ steps. In each window, a teacher policy first runs ahead for $L$ steps of standard GRPO, generating rollouts, receiving verifiable outcome rewards, and updating its weights. At the end of the window, we freeze this updated teacher checkpoint and use its log-probabilities to score every token of the trajectories generated during the window. A student policy then replays those exact batches in chronological order without generating any rollouts of its own, using off-policy importance weighting relative to each batch's generating teacher and per-token advantages derived from the frozen look-ahead teacher. Because teacher and student evaluate every token under the exact same input prefix, the teacher's GRPO updates provide context-matched hindsight.

Throughout this section, we denote the student policy at student training step $b$ as $\pi^b_S$ and the teacher policy at teacher training step $a$ as $\pi^a_T$; when the student replays the batch generated at step $b$ within a window, the generating teacher checkpoint is denoted $\pi^b_T$. Algorithm~\ref{alg:ophd} summarizes one look-ahead window. Below, we detail the teacher look-ahead phase (Section~\ref{sec:teacher-update}), the student replay update and bounded token-level advantages (Section~\ref{sec:student-update}), our multi-domain extension MOPHD with one online teacher per domain (Figure~\ref{fig:mophd-hero}, Section~\ref{sec:mophd}), and a compute cost comparison against GRPO and OPD (Section~\ref{sec:cost-est}).

\vspace{-6pt}
\begin{algorithm}[H]
\caption{Off-Policy Hindsight Distillation (OPHD) and Multi-Teacher Extension (MOPHD)}
\label{alg:ophd}
\linespread{0.86}\selectfont\scriptsize
\begin{algorithmic}[1]
\Require Initial policy $\pi_0$, look-ahead window $L$, clipping threshold $C$, domains $\mathcal{D}$ ($|\mathcal{D}|=1$ for OPHD; $|\mathcal{D}|>1$ for MOPHD), variant $\in \{\text{D}, \text{V+D}\}$
\State Initialize student $\pi_S \leftarrow \pi_0$ and teacher(s) $\pi_{T_d} \leftarrow \pi_0$ for each $d \in \mathcal{D}$
\For{each training window}
    \For{each domain $d \in \mathcal{D}$} \Comment{Phase 1: Teacher look-ahead (GRPO)}
        \State $\mathcal{B}_d \leftarrow [\,]$
        \For{$b = 1, \dots, L$}
            \State Sample batch $x$ from domain $d$ and generate $G$ rollouts $y^{(1:G)} \sim \pi^b_{T_d}(\cdot \mid x)$
            \State Evaluate rewards $r_{1:G}$, compute GRPO advantages $A_i$ (Eq.~\ref{eq:grpo-advantage}), and cache $\log \pi^b_{T_d}$
            \State Append $(x, y^{(1:G)}, \log \pi^b_{T_d}, A_{1:G})$ to buffer $\mathcal{B}_d$; update $\pi_{T_d}$ with GRPO
        \EndFor
        \State Freeze look-ahead teacher $\pi^{(L)}_{T_d} \leftarrow \mathrm{sg}[\pi_{T_d}]$
    \EndFor
    \For{$b = 1, \dots, L$} \Comment{Phase 2: Student off-policy replay (no rollouts)}
        \State Zero student gradients
        \For{each domain $d \in \mathcal{D}$}
            \State Pop $b$-th cached batch $(x, y^{(1:G)}, \log \pi^b_{T_d}, A_{1:G})$ from $\mathcal{B}_d$
            \State Score tokens with $\pi^{(L)}_{T_d}$ and $\pi^b_S$ under identical prefixes $h_{i,t}$ to get $D_{i,t}$ (Eqs.~\ref{eq:psi}--\ref{eq:smopd-psi})
            \State Form per-token advantage $A_{i,t}$ (Eq.~\ref{eq:stud-adv}) and importance ratio $\rho_{i,t} = \pi^b_S / \pi^b_{T_d}$ (Eq.~\ref{eq:importance-ratio})
            \State Accumulate gradient of clipped surrogate $\mathcal{L}_d$ (Eq.~\ref{eq:loss}; token-mean or seq-token-mean, Eq.~\ref{eq:loss-agg})
        \EndFor
        \State Update student $\pi_S$ using accumulated gradients \Comment{Teacher and student continue independently}
    \EndFor
\EndFor
\end{algorithmic}
\end{algorithm}

\subsection{Teacher update: Experience look-ahead}
\label{sec:teacher-update}
The teacher leads the student in training and uses the experience gained from this lead to provide dense supervision back to the student. For a set window size $L$, the teacher generates trajectories and updates on them with GRPO. For each input $x$, a group of $G$ rollouts $\{y^{(1)}, y^{(2)}, \dots, y^{(G)}\}$ with rewards $\{r_1, r_2, \dots, r_G\}$ are sampled from the teacher auto-regressively. We use the standard GRPO advantage to train the teacher:
\begin{equation}
\label{eq:grpo-advantage}
\bar r=\frac1G\sum_{j=1}^G r_j,\qquad
\sigma_r=\sqrt{\frac1G\sum_{j=1}^G(r_j-\bar r)^2},\qquad
A_i=
\begin{cases}
    (r_i-\bar r)/\sigma_r,&\sigma_r>0,\\
    0,&\sigma_r=0.
\end{cases}
\end{equation}
At the end of each window, we obtain a frozen look-ahead teacher policy $\pi^{(L)}_T$ that scores all rollouts generated during that window. Across consecutive windows, the teacher and student continue updating independently from their respective latest checkpoints, without syncing the teacher's weights back to the student.

\subsection{Student update}
\label{sec:student-update}
The rollouts generated by the teacher throughout the window are reused in order of generation to compute a per-token distillation score $D_{i,t}$. This rollout reuse is the main source of OPHD's time and compute efficiency:
\begin{align}
    \label{eq:psi}
    \psi_{i,t} :=&~\log \pi^{(L)}_T(y^{(i)}_t \mid h_{i,t}) - \log \pi^b_S(y^{(i)}_t \mid h_{i,t}),\\
    \hat{\psi}_{i,t} :=&~\frac{\text{clip}(\psi_{i,t}, -C, C)}{C},\\
    D_{i,t} :=&~\text{sg}[\hat{\psi}_{i,t}].
\end{align}
Here $y^{(i)}_t$ is the sampled token at position $t$, $h_{i,t}$ denotes the context containing the input prompt and all previously generated tokens, $\text{sg}[\cdot]$ is the stop-gradient operator, and $C$ is the clipping hyperparameter. By construction, $|\hat{\psi}_{i,t}| \leq 1$, so $D_{i,t} \in [-1, 1]$.

Using $D_{i,t}$, we construct two per-token advantages $A_{i,t}$ to train the student, corresponding to our distillation-only variant OPHD (D) and verifier-plus-distillation variant OPHD (V+D):
\begin{equation}
    \label{eq:stud-adv}
    A^{\text{shape}}_{i,t} = D_{i,t}, \qquad A^{\text{vershape}}_{i,t} = A_i + |A_i| \cdot D_{i,t}.
\end{equation}
Scaling the bounded score $D_{i,t}$ by $|A_i|$ keeps both components on the same scale and preserves the sign of the verifiable outcome advantage $A_i$: since $D_{i,t} \in [-1, 1]$, token-level shaping modulates credit within $[0, 2A_i]$ when $A_i > 0$ and $[2A_i, 0]$ when $A_i < 0$, without reversing the outcome direction.

To correct for replaying off-policy teacher trajectories, the importance ratio is defined relative to the generating teacher policy $\pi^b_T$:
\begin{equation}
    \label{eq:importance-ratio}
    \rho_{i,t} = \frac{\pi^b_S(y^{(i)}_t \mid h_{i,t})}{\pi^b_T(y^{(i)}_t \mid h_{i,t})}.
\end{equation}
This advantage and importance ratio are plugged into the standard PPO clipped surrogate objective:
\begin{equation}
    \label{eq:loss}
    \mathcal{L}_{\text{OPHD}} = \mathbb{E}\!\left[\min\!\left(\rho_{i,t} \cdot A_{i,t},\; \text{clip}(\rho_{i,t}, 1 - \epsilon, 1 + \epsilon) \cdot A_{i,t}\right)\right].
\end{equation}
The student maximizes $\mathcal{L}_{\text{OPHD}}$ over the $L$ replayed batches in the window.

\subsection{Multi-Teacher Off-Policy Hindsight Distillation (MOPHD)}
\label{sec:mophd}
When models are trained on multiple domains, a training batch typically contains a mixture of prompts from different domains \citep{mopd2026}. OPHD can be applied directly in this setting with a single teacher trained on mixed batches. To extend OPHD to MOPHD (Figure~\ref{fig:mophd-hero}), we instead use domain-pure batches containing tasks from only one domain, interleaving them so that each student update consists of one batch from each domain.

In this multi-teacher setting, we initialize one domain teacher $\pi_{T_d}$ per domain $d$. Within each training window, $\pi_{T_d}$ generates and updates on $L$ domain-pure batches from domain $d$, and its frozen window-end checkpoint $\pi^{(L)}_{T_d}$ provides distillation scores for that domain. Each student step replays one batch from every domain, accumulating gradients across domains before taking a parameter update. Keeping batches domain-pure ensures consistent sample counts per teacher update; with mixed batches, each batch would trigger an update for every domain teacher in the worst case with varying numbers of samples per teacher.

The main change in MOPHD replaces $\pi_T^{(L)}$ in Eq.~\ref{eq:psi} with the corresponding domain teacher $\pi_{T_d}^{(L)}$:
\begin{equation}
    \label{eq:smopd-psi}
    \psi^d_{i,t} := \log \pi^{(L)}_{T_d}(y^{(i)}_t \mid h_{i,t}) - \log \pi^b_S(y^{(i)}_t \mid h_{i,t}).
\end{equation}
This yields the per-domain OPHD objective $\mathcal{L}_d$ for each domain batch, and the combined MOPHD objective is:
\begin{equation}
    \mathcal{L}_{\text{MOPHD}} = \sum_{d} \mathcal{L}_d.
\end{equation}

Single-domain training averages the loss across all model-generated tokens in the batch (``token-mean''). For multi-domain training, we instead average the loss over generated tokens within each rollout and then average equally across rollouts in the batch (``seq-mean-token-mean''), which stabilizes training and prevents long-horizon domains like agentic tool calling from dominating shorter domains such as IF and Search. Eq.~\ref{eq:loss-agg} defines both aggregations, where $B$ is the batch size, $m_{i,t} \in \{0, 1\}$ is the response mask ($m_{i,t} = 1$ for model-generated tokens and $0$ for prompts or tool responses), and $o_i = \sum_t m_{i,t}$ is the generated response length of rollout $i$:
\begin{equation}
    \label{eq:loss-agg}
    \mathcal{L}_{\text{tok}} = \frac{\sum_i\sum_t\mathcal{L}_{i,t}\cdot m_{i,t}}{\sum_i\sum_t m_{i,t}}, \qquad \mathcal{L}_{\text{seq-tok}} = \frac{1}{B}\sum_{i=1}^{B}\left(\frac{1}{o_i}\sum_{t} \mathcal{L}_{i,t}\cdot m_{i,t} \right).
\end{equation}

\subsection{Computation Cost Comparison}
\label{sec:cost-est}
Three main components separate GRPO, OPD, and OPHD in compute and wall-clock time per step:
\begin{itemize}[nosep]
    \item Rollout generation, $t_{\text{gen}}$: time spent generating trajectories.
    \item Weight update, $t_{\text{update}}$: time spent computing gradients and updating model weights.
    \item Scoring, $t_{\text{score}}$: time spent in a forward pass to compute token log-probabilities (for importance ratios or per-token distillation advantages).
\end{itemize}
In LLM RL, these follow $t_{\text{gen}} \gg t_{\text{update}} > t_{\text{score}}$. The per-step costs on a single domain are therefore:
\begin{align}
    \label{eq:time-taken}
    t_{\text{GRPO}} &= t_{\text{gen}} + t_{\text{update}} + t_{\text{score}},\\
    t_{\text{OPD}} &= 2\,t_{\text{gen}} + 2\,t_{\text{update}} + 3\,t_{\text{score}},\\
    t_{\text{OPHD}} &= t_{\text{gen}} + 2\,t_{\text{update}} + 3\,t_{\text{score}}.
\end{align}
In OPHD, the three scoring passes correspond to the generating teacher log-probabilities $\log \pi_T^b$, the frozen look-ahead teacher log-probabilities $\log \pi_T^{(L)}$, and the student log-probabilities $\log \pi_S^b$. Because rollout generation dominates total time and is never repeated for the student, we expect $t_{\text{GRPO}} < t_{\text{OPHD}} \ll t_{\text{OPD}}$.

Note that this comparison considers same-size OPD where the teacher is trained via GRPO (including teacher training cost); using a larger out-of-the-box teacher changes the accounting. Similarly, in multi-domain MOPD \citep{mopd2026}, each of the $D$ domain teachers trains on only its own slice of the mixed dataset, so total teacher generation across domains matches one pass of the mixed data plus a second student generation pass ($\approx 2\,t_{\text{gen}}$, comparable to OPD). MOPHD eliminates the student generation pass, keeping training time close to GRPO.

\clearpage
\section{Experimental Setup}
\enlargethispage{0.8\baselineskip}
\vspace{-4pt}

Rigorous evaluation is especially important for RL and self-distillation methods, where narrow experimental setups can produce gains that fail to hold in realistic post-training pipelines. Much of the recent literature building on SDPO and OPSD \citep{sdpo,opsd} evaluates primarily on instruction-tuned (non-thinking) checkpoints or leaves training and evaluation reasoning modes mismatched \citep{penaloza2026pidistill,yu2026pbsd,wang2026skillsd,xu2026betaopsd}. Similarly, many studies focus on single-turn mathematics or standalone QA benchmarks that modern model families such as Qwen3 have already been heavily post-trained on \citep{qwen3}, or combine self-distillation with GRPO using small distillation weights that make it hard to isolate the incremental contribution of dense supervision \citep{skillrl,wang2026skillsd,sdar,rlsd}. Yet controlled evaluations on thinking models and multi-turn agentic tasks consistently show that methods validated on instruct models or narrow benchmarks often stall or degrade on long reasoning traces \citep{reasoning_degrades,kaur2026rethinking,privilegedbutbiased2026,privilegedlikelihoodautomaticallyvalue2026,doessdimprovereasoning2026,methodsbetteragentsreality2026}.

We design our experimental protocol to reflect realistic model-training workloads while remaining affordable and reproducible under modest compute:
\begin{itemize}[nosep, leftmargin=*]
    \item \textbf{Thinking models with measurable headroom.} We train and evaluate strictly in thinking mode on Qwen3-8B \citep{qwen3}, testing dense supervision directly in the long-reasoning regime where sparse outcomes struggle most. We deliberately avoid the newest open releases, whose extensive post-training already saturates most public training sets and benchmarks, leaving too little headroom to cleanly measure RL gains or separate competing methods.
    \item \textbf{High-headroom practical domains and retention checks.} Rather than optimizing on already-saturated math or standalone coding benchmarks, we target three practical domains where meaningful headroom remains: verifiable instruction following, multi-turn tool-based search QA, and dual-control agentic tool calling ($\tau^2$-bench), evaluated both individually and in a balanced mixed-domain RL mixture. We reserve math, coding, and general QA benchmarks as out-of-domain retention checks (Table~\ref{tab:out-of-domain}).
    \item \textbf{Controlled baselining and low-variance evaluation.} We compare all seven external baselines alongside fixed-teacher ablations under the exact same starting checkpoint, difficulty-filtered training splits, verifier harnesses, and wall-clock accounting. To reduce sampling noise across long, stochastic rollouts, every validation score is reported as $\mathrm{mean}@4$ (averaged over 4 independent rollouts per prompt, with standard errors across prompts in Table~\ref{tab:mix-rl-results-full}) rather than single-sample accuracy, alongside full per-step timing breakdowns.
\end{itemize}

\vspace{-4pt}
\subsection{Domains and Data}
\vspace{-3pt}
We evaluate across three practical reasoning domains: Instruction Following (IF), Tool-based Search (Search), and Agentic Tool Call (ATC). These domains span single-turn constraint satisfaction through long-horizon, multi-turn tool execution, and test policy improvement rather than parametric knowledge memorization. Table~\ref{tab:datasets} summarizes the training and validation splits for each domain.

\begin{table}[!b]
 \vspace{-4pt}
 \centering
 \caption{Training and validation data per domain. Each Search-QA validation set is a seeded random sample of at most 128 questions.}
 \label{tab:datasets}
 \footnotesize
 \renewcommand{\arraystretch}{0.80}
 \begin{tabular}{l l r l r}
 \toprule
 \textbf{Domain} & \textbf{Train dataset} & \textbf{\#Train} & \textbf{Validation dataset} & \textbf{\#Val} \\
 \midrule
 \multirow{2}{*}{Instruction Following}
   & \multirow{2}{*}{Nemotron-RL IF} & \multirow{2}{*}{1{,}720}
   & Nemotron-RL IF (test) & 500 \\
   & & & IFBench & 300 \\
 \midrule
 \multirow{7}{*}{Tool-based Search}
   & \multirow{2}{*}{NQ} & \multirow{2}{*}{1{,}045}
   & NQ & 128 \\
   & & & TriviaQA & 128 \\
   & \multirow{2}{*}{HotpotQA} & \multirow{2}{*}{1{,}882}
   & PopQA & 128 \\
   & & & HotpotQA & 128 \\
   & & & 2WikiMultiHopQA & 128 \\
   & & & MuSiQue & 128 \\
   & & & Bamboogle & 125 \\
 \midrule
 \multirow{4}{*}{Agentic Tool Call}
   & \multirow{4}{*}{AReaL-$\tau^2$} & \multirow{4}{*}{999}
   & AReaL-$\tau^2$ (held-out) & 100 \\
   & & & $\tau^2$-bench Airline & 50 \\
   & & & $\tau^2$-bench Retail & 114 \\
   & & & $\tau^2$-bench Telecom & 114 \\
 \bottomrule
 \end{tabular}
\end{table}

\paragraph{Instruction Following (IF).}
We use the Nemotron-RL instruction-following dataset from NeMo Gym \citep{nemo-gym}, holding out 500 tasks for in-domain validation and evaluating out-of-distribution generalization on the full IFBench suite \citep{ifbench}. We use the binary verifier, which assigns reward $1$ when all constraints are satisfied and $0$ otherwise.

\paragraph{Tool-based Search (Search).}
Following standard multi-hop search RL setups \citep{sdar,skillrl}, we train on Natural Questions (NQ) \citep{nq} and HotpotQA \citep{hotpotqa} with binary answer verifiers. We validate on held-out partitions of NQ and HotpotQA as well as five out-of-distribution QA benchmarks: TriviaQA \citep{triviaqa}, PopQA \mbox{\citep{popqa}}, 2WikiMultiHopQA \citep{multihopqa}, MuSiQue \citep{musique}, and Bamboogle \citep{bamboogle}, sampling at most 128 questions per validation set (Table~\ref{tab:datasets}).

\paragraph{Agentic Tool Call (ATC).}
We train on the AReaL-$\tau^2$ dataset \citep{tau2areal} with binary environment verifiers, holding out 100 tasks for in-domain validation and evaluating generalization across the full $\tau^2$-bench suite (Airline, Retail, and Telecom) \citep{tau2-bench}. For both training and validation, we use FP8-quantized Qwen3.8-27B \citep{qwen38} as the user simulator.

\paragraph{Difficulty filtering and mixed-domain mixture.}
For every training split, we measure the base model's mean success rate over 8 samples ($\mathrm{MSR}@8$) using Qwen3-8B in thinking mode \citep{qwen3} and retain tasks with $\mathrm{MSR} \in [0.125, 0.75]$ (solved at least 1 and at most 6 times out of 8). Filtering out trivially solved or unsolved prompts reduces degenerate zero-advantage groups during RL training, and the exact same filtered splits are used across all methods. For joint multi-domain training (Mix RL), we balance the three domains by combining all 999 filtered ATC tasks with 1{,}000 sampled IF tasks and 1{,}001 sampled Search tasks, for 3{,}000 training tasks in total.

\subsection{Objective and Training Details}
We evaluate both OPHD student objectives from Eq.~\ref{eq:stud-adv}: distillation only, OPHD (D) ($A^{\text{shape}}_{i,t}$), and verifier plus distillation, OPHD (V+D) ($A^{\text{vershape}}_{i,t}$). We use a look-ahead window of $L = 8$ steps for single-teacher OPHD; in Mix RL MOPHD, each of the three domain teachers updates on 8 domain-pure batches per window, and the student accumulates gradients across one batch per domain for 8 student updates per window.

We compare against seven external baselines: GRPO \citep{grpo2024}, OPD \citep{OPD2024}, MOPD \citep{mopd2026} (Mix RL only), SDPO \citep{sdpo}, SAF-OPD \citep{safopd}, RLSD \citep{rlsd}, and SDAR \citep{sdar}, using official code for SDPO and SDAR and faithful re-implementations for the rest. To isolate our bounded token score $D_{i,t}$ from online replay, we also run fixed-teacher ablations (OPD advantage via Eq.~\ref{eq:stud-adv} and MOPD advantage via Eq.~\ref{eq:smopd-psi}) with pre-trained GRPO teachers, without $A_i$ or look-ahead windows. Each run is evaluated once at its final validation checkpoint using $\mathrm{mean}@4$ accuracy (4 rollouts per prompt).

All runs use batch size 32, $G = 8$ rollouts per prompt, and clipping threshold $C = 0.005$ (clipping roughly 20\% of tokens to bound advantage outliers without blocking gradients, which flow through $\rho_{i,t}$ in Eq.~\ref{eq:importance-ratio}). We train for 1 epoch on IF and Search, and 2 epochs on ATC (which has fewer tasks) and Mix RL (186 steps, validated every 20 steps through step 180). All baselines, teacher updates, fixed-teacher ablations, and OPHD (D) student updates use a learning rate of $10^{-5}$, while OPHD (V+D) and MOPHD (D) use higher student learning rates ($2\times 10^{-5}$ to $5\times 10^{-5}$). Complete optimization settings, baseline hyperparameters, and per-setting learning rates appear in Appendix~\ref{app:hyperparameters} (Tables~\ref{tab:hyperparameters} and~\ref{tab:learning-rates}).

\FloatBarrier
\section{Results}

We now evaluate OPHD and MOPHD across both mixed-domain (Section~\ref{sec:results-mix}) and single-domain (Section~\ref{sec:results-single}) training on Qwen3-8B in thinking mode. Our experiments answer three questions: (1) whether hindsight distillation outperforms both sparse RLVR (GRPO) and dense distillation or self-distillation baselines, (2) whether rollout reuse achieves this at near-GRPO wall-clock cost as predicted in Section~\ref{sec:cost-est}, and (3) how these methods behave on thinking-mode, multi-turn agentic workloads where privileged-information self-distillation often struggles.

\newpage
\subsection{Mix RL}
\label{sec:results-mix}
\begin{figure}[!htbp]
  \vspace{-6pt}
  \centering
  \begin{tikzpicture}
    \begin{axis}[
      scale only axis, width=12.4cm, height=3.55cm,
      xmin=0.82, xmax=2.30, ymin=28.4, ymax=40.4,
      xtick={1.0,1.25,1.5,1.75,2.0,2.25},
      xticklabels={$1.0\times$,$1.25\times$,$1.5\times$,$1.75\times$,$2.0\times$,$2.25\times$},
      ytick={30,32,34,36,38,40},
      xlabel={Relative step time (nGRPO)},
      ylabel={Mix RL Avg Acc.\ (\%)},
      xlabel style={font=\scriptsize, yshift=2pt},
      ylabel style={font=\scriptsize, yshift=-3pt},
      tick label style={font=\scriptsize},
      axis lines*=left, grid=both, grid style={dashed, gray!25},
      clip=false,
      legend style={
        at={(0.5,1.04)}, anchor=south,
        legend columns=6, draw=none, fill=none,
        font=\tiny,
        /tikz/every even column/.append style={column sep=4pt}
      },
    ]
      \draw[dashed, gray!55, thin] (axis cs:1.0,28.4) -- (axis cs:1.0,40.4);
      \addplot[only marks, mark=square*, mark size=2.1pt, color=cGrpo] coordinates {(1.00,35.7)};
      \addplot[only marks, mark=*, mark size=1.9pt, color=cPiSd] coordinates {(1.21,29.6) (1.07,35.0) (1.15,37.2)};
      \addplot[only marks, mark=triangle*, mark size=2.4pt, color=cMopd] coordinates {(2.01,35.8) (1.99,36.9) (2.09,37.5)};
      \addplot[only marks, mark=diamond*, mark size=2.6pt, color=cOphdD] coordinates {(1.15,37.5)};
      \addplot[only marks, mark=diamond*, mark size=2.8pt, color=cOphdVD] coordinates {(1.19,38.2)};
      \addplot[only marks, mark=star, mark size=3.4pt, thick, color=cMophd] coordinates {(1.15,38.9)};
      \legend{GRPO, PI Self-Distill., Separate Teacher, OPHD (D), OPHD (V+D), MOPHD (D)}
      \node[font=\scriptsize, anchor=west, xshift=3pt, yshift=1.5pt, color=cMophd] at (axis cs:1.15,38.9) {\textbf{MOPHD (D)}};
      \node[font=\scriptsize, anchor=west, xshift=3pt, color=cOphdVD] at (axis cs:1.19,38.2) {\textbf{OPHD (V+D)}};
      \node[font=\scriptsize, anchor=west, xshift=3pt, yshift=-1.5pt, color=cOphdD!75!black] at (axis cs:1.15,37.5) {OPHD (D)};
      \node[font=\scriptsize, anchor=east, xshift=-3pt, color=cPiSd!85!black] at (axis cs:1.15,37.2) {SDAR};
      \node[font=\scriptsize, anchor=south, yshift=2pt, color=cGrpo] at (axis cs:1.00,35.7) {GRPO};
      \node[font=\scriptsize, anchor=west, xshift=3pt, color=cPiSd!85!black] at (axis cs:1.07,35.0) {RLSD};
      \node[font=\scriptsize, anchor=west, xshift=3pt, color=cPiSd!85!black] at (axis cs:1.21,29.6) {SDPO};
      \node[font=\scriptsize, anchor=south, yshift=2pt, color=cMopd!75!black] at (axis cs:2.09,37.5) {SAF-OPD};
      \node[font=\scriptsize, anchor=east, xshift=-3pt, color=cMopd!75!black] at (axis cs:1.99,36.9) {MOPD};
      \node[font=\scriptsize, anchor=north, yshift=-2pt, color=cMopd!75!black] at (axis cs:2.01,35.8) {OPD};
    \end{axis}
  \end{tikzpicture}
  \vspace{-5pt}
  \caption{Mixed-domain RL accuracy vs.\ relative step time (nGRPO; higher and further left is better). MOPHD (D) and OPHD (V+D) dominate the top-left Pareto frontier near GRPO ($1.0\times$), while separate-teacher methods cluster near $2.0\times$ (Table~\ref{tab:mix-rl-results}).}
  \label{fig:pareto-mix}
  \vspace{-6pt}
\end{figure}
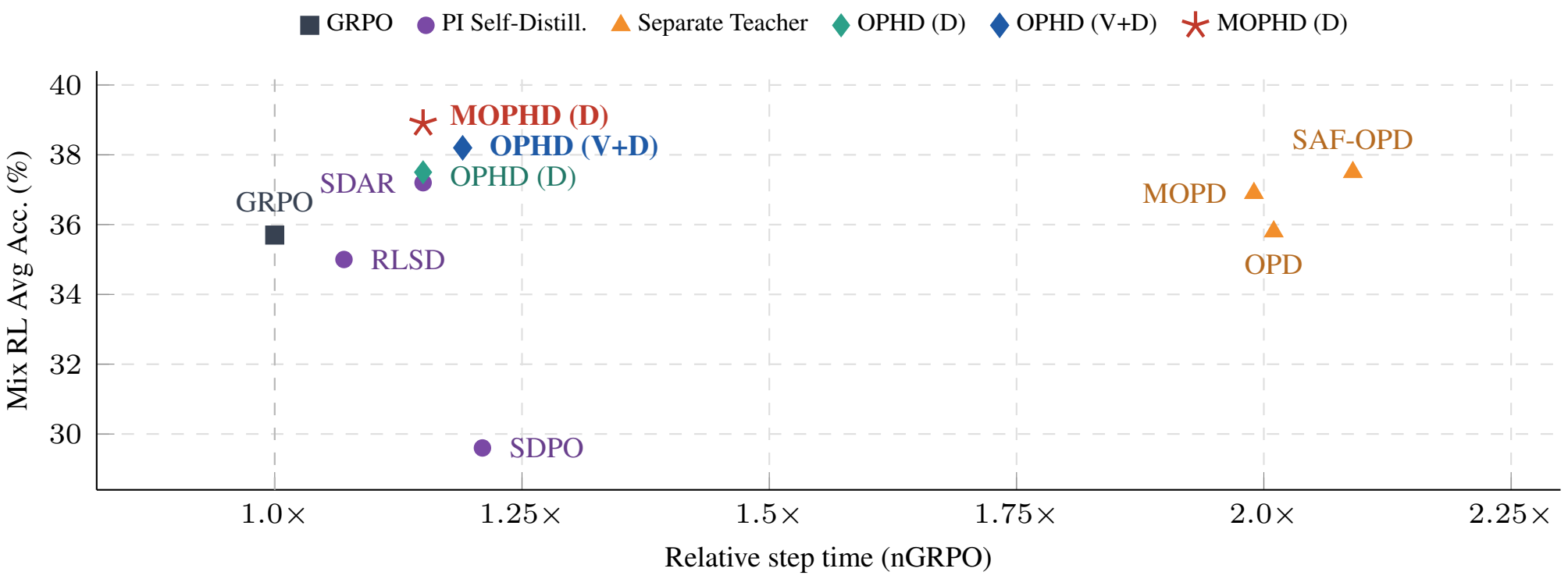

\enlargethispage{0.8\baselineskip}
Table~\ref{tab:mix-rl-results} and Figure~\ref{fig:pareto-mix} report domain-average accuracy and normalized step time in mixed-domain training (full per-dataset accuracies and standard errors appear in Appendix~\ref{app:mix-rl-full}, Table~\ref{tab:mix-rl-results-full}). \textbf{MOPHD (D)} achieves the highest overall accuracy at $38.9\%$, outperforming GRPO by $+3.2$ points, OPD by $+3.1$ points, MOPD by $+2.0$ points, and the base model by $+9.6$ points. Single-teacher \textbf{OPHD (V+D)} reaches $38.2\%$ overall, also outperforming every external baseline including SAF-OPD ($37.5\%$), while \textbf{OPHD (D)} matches SAF-OPD ($37.5\%$) at roughly half the step time. As Figure~\ref{fig:pareto-mix} illustrates, MOPHD (D) and OPHD (V+D) dominate the top-left Pareto frontier near GRPO's step time ($1.15\times$--$1.19\times$), whereas separate-teacher methods cluster near $2\times$.

Looking across individual domains, the gains on instruction following (IF) and agentic tool calling (ATC) stand out. MOPHD (D) leads IF by a wide margin ($44.6\%$ vs.\ $40.2\%$ for GRPO), while on the long-horizon ATC tasks, GRPO ($29.9\%$) and OPD ($29.6\%$) make limited progress whereas both OPHD (D) ($37.9\%$) and OPHD (V+D) ($38.4\%$) improve by $+8.0$ to $+8.5$ points over GRPO. By contrast, privileged-information self-distillation struggles on long-horizon domains: SDPO drops well below GRPO on Search ($23.5\%$ vs.\ $37.0\%$) and ATC ($26.1\%$ vs.\ $29.9\%$), and RLSD falls behind GRPO on ATC ($27.2\%$).

\calloutbox{Mix RL Takeaway}{MOPHD (D) reaches the highest overall accuracy ($38.9\%$, $+3.2$ pts over GRPO and $+2.0$ pts over MOPD) at $1.15\times$ GRPO step time (vs.\ $1.99\times$ for MOPD), while single-teacher OPHD (V+D) hits $38.2\%$ ($+8.5$ pts on $\tau^2$-bench) at $1.19\times$.}

\begin{table}[!htbp]
  \vspace{-4pt}
  \centering
  \caption{Mixed-domain RL: domain-average accuracy (\%) and relative step time (nGRPO). Best accuracy per column is in \textbf{bold}. Per-dataset results with standard errors appear in Table~\ref{tab:mix-rl-results-full}. $^\dagger$Includes GRPO teacher training time.}
  \label{tab:mix-rl-results}
  \footnotesize
  \renewcommand{\arraystretch}{0.86}
  \begin{tabular}{l ccc >{\columncolor{cRowAvg}}c c}
  \toprule
  & \multicolumn{4}{c}{\textbf{Accuracy}} & \textbf{Time} \\
  \cmidrule(lr){2-5} \cmidrule(lr){6-6}
  \textbf{Method} & \textbf{IF} & \textbf{Search} & \textbf{ATC} & \textbf{Avg} & \textbf{nGRPO} \\
  \midrule
  Qwen3-8B (Thinking)
    & \dmean{37.5, 30.9} & \dmean{26.2, 56.6, 22.7, 29.9, 23.4, 9.6, 41.4} & \dmean{32.8, 29.0, 22.1, 11.6} & \ravg
    & \tratio{} \\
  \midrule
  \multicolumn{6}{l}{\textit{Baselines}} \\
  GRPO
    & \dmean{44.3, 36.1} & \dmean{35.7, 62.3, 31.6, 40.8, 31.2, 13.5, 44.2} & \dmean{39.5, 33.0, 32.2, 14.9} & \ravg
    & \tbase{378.6, 26.3, 8.6} \\
  OPD$^\dagger$
    & \dmean{45.1, 35.7} & \dmean{36.7, 62.5, 29.9, 42.8, 30.5, 13.9, 45.8} & \dmean{40.2, 32.5, 27.4, 18.4} & \ravg
    & \tratio{747.9, 51.8, 31.0} \\
  MOPD$^\dagger$
    & \dmean{45.4, 34.2} & \dmean{31.4, 62.7, 30.5, 39.6, 32.4, 14.3, 42.8} & \dmean{43.2, 39.0, 38.4, 17.8} & \ravg
    & \tratio{708.7, 74.2, 39.6} \\
  SDPO
    & \dmean{42.6, 35.6} & \dmean{28.7, 41.0, 17.2, 18.0, 27.5, 6.4, 25.6} & \dmean{37.0, 29.5, 24.8, 13.2} & \ravg
    & \tratio{440.1, 43.9, 14.5} \\
  SAF-OPD$^\dagger$
    & \dmean{45.0, 35.0} & \textbf{\dmean{36.9, 61.7, 27.9, 41.2, 36.9, 14.5, 45.8}} & \dmean{49.0, 36.0, 35.3, 18.0} & \ravg
    & \tratio{776.6, 54.8, 33.6} \\
  RLSD
    & \dmean{43.4, 38.6} & \dmean{39.1, 62.1, 29.9, 35.2, 36.5, 11.7, 42.6} & \dmean{33.0, 29.0, 30.3, 16.4} & \ravg
    & \tratio{392.8, 36.4, 13.2} \\
  SDAR
    & \dmean{43.4, 33.8} & \dmean{35.0, 64.6, 29.7, 38.9, 33.0, 11.3, 48.2} & \dmean{46.2, 44.0, 34.9, 17.8} & \ravg
    & \tratio{414.5, 38.2, 20.9} \\
  \midrule
  \multicolumn{6}{l}{\textit{Ours}} \\
  OPD advantage$^\dagger$
   & \dmean{46.2, 36.2} & \dmean{35.9, 62.3, 28.1, 39.3, 28.5, 13.3, 44.8} & \dmean{40.5, 35.0, 28.7, 15.8} & \ravg
   & \tratio{746.5, 51.7, 31.7} \\
  MOPD advantage$^\dagger$
    & \dmean{44.9, 35.8} & \dmean{32.6, 63.1, 28.9, 38.3, 33.0, 12.9, 44.0} & \dmean{43.8, 36.0, 37.5, 17.1} & \ravg
    & \tratio{707.5, 73.7, 49.3} \\
  \rowcolor{cRowOurs} OPHD (D)
    & \dmean{42.0, 35.2} & \dmean{35.7, 62.5, 26.2, 39.3, 32.8, 11.7, 43.6} & \dmean{47.8, 45.5, 34.2, 23.9} & \ravg
    & \tratio{397.9, 52.3, 23.3} \\
  \rowcolor{cRowOurs} OPHD (V+D)
    & \dmean{43.2, 33.6} & \textbf{\dmean{36.5, 62.3, 32.6, 38.1, 36.7, 13.3, 44.8}} & \textbf{\dmean{46.0, 45.5, 39.5, 22.4}} & \ravg
    & \tratio{405.6, 56.9, 27.5} \\
  \rowcolor{cRowOurs} MOPHD (D)
    & \textbf{\dmean{48.8, 40.4}} & \dmean{35.4, 63.9, 32.2, 38.7, 30.1, 13.7, 45.2} & \dmean{48.8, 39.5, 33.3, 18.6} & \textbf{\ravg}
    & \tratio{395.1, 56.9, 25.0} \\
  \bottomrule
  \end{tabular}
  \vspace{-6pt}
\end{table}

\clearpage

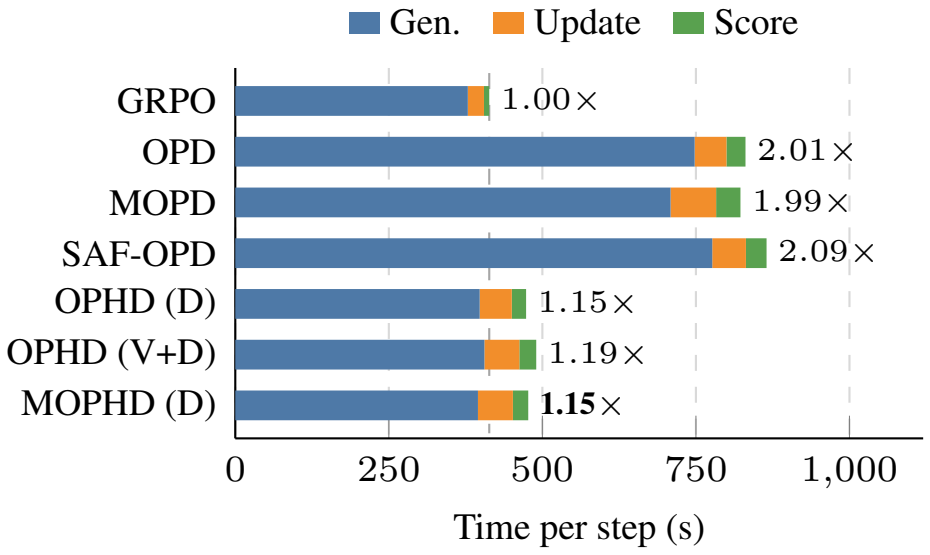
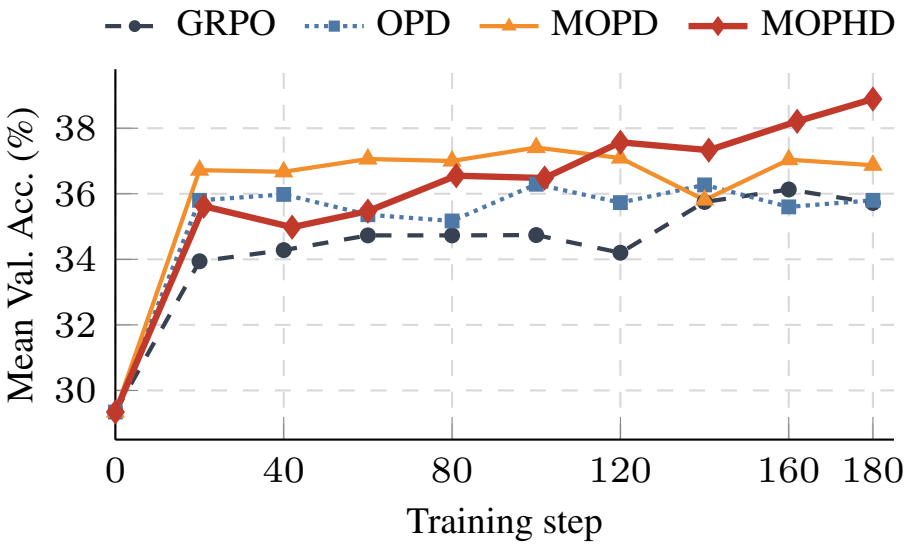
\begin{figure}[!htbp]
  \centering
  \begin{subfigure}[t]{0.485\linewidth}
    \centering
    \begin{tikzpicture}
      \begin{axis}[
        xbar stacked,
        scale only axis,
        width=4.55cm,
        height=2.45cm,
        bar width=5.6pt,
        xmin=0, xmax=1120,
        xtick={0,250,500,750,1000},
        xlabel={Time per step (s)},
        xlabel style={font=\scriptsize, yshift=2pt},
        tick label style={font=\scriptsize},
        ytick={0,1,2,3,4,5,6},
        yticklabels={GRPO,OPD,MOPD,SAF-OPD,OPHD (D),OPHD (V+D),MOPHD (D)},
        y dir=reverse,
        ymin=-0.65, ymax=6.65,
        axis lines*=left,
        xmajorgrids=true,
        grid style={dashed, gray!30},
        legend style={
          at={(0.5,1.04)}, anchor=south,
          legend columns=3,
          draw=none, fill=none,
          font=\scriptsize,
          inner sep=0pt,
          /tikz/every even column/.append style={column sep=4pt}
        },
        legend image code/.code={%
          \draw[#1, draw=none] (0cm,-0.06cm) rectangle (0.20cm,0.08cm);
        },
      ]
        \addplot+[fill=cGen, draw=none] coordinates {
          (378.6,0) (747.9,1) (708.7,2) (776.6,3)
          (397.9,4) (405.6,5) (395.1,6)
        };
        \addplot+[fill=cUpd, draw=none] coordinates {
          (26.3,0) (51.8,1) (74.2,2) (54.8,3)
          (52.3,4) (56.9,5) (56.9,6)
        };
        \addplot+[fill=cSco, draw=none] coordinates {
          (8.6,0) (31.0,1) (39.6,2) (33.6,3)
          (23.3,4) (27.5,5) (25.0,6)
        };
        \draw[dashed, gray!70, thin] (axis cs:413.5,-0.55) -- (axis cs:413.5,6.55);
        \node[anchor=west, font=\tiny, inner sep=2pt] at (axis cs:413.5,0) {$1.00\times$};
        \node[anchor=west, font=\tiny, inner sep=2pt] at (axis cs:830.7,1) {$2.01\times$};
        \node[anchor=west, font=\tiny, inner sep=2pt] at (axis cs:822.5,2) {$1.99\times$};
        \node[anchor=west, font=\tiny, inner sep=2pt] at (axis cs:865.0,3) {$2.09\times$};
        \node[anchor=west, font=\tiny, inner sep=2pt] at (axis cs:473.5,4) {$1.15\times$};
        \node[anchor=west, font=\tiny, inner sep=2pt] at (axis cs:490.0,5) {$1.19\times$};
        \node[anchor=west, font=\tiny, inner sep=2pt] at (axis cs:477.0,6) {\textbf{1.15$\times$}};
        \legend{Gen., Update, Score}
      \end{axis}
    \end{tikzpicture}
    \vspace{-4pt}
    \caption{Per-step wall-clock time breakdown.}
    \label{fig:timing-bars}
  \end{subfigure}\hfill
  \begin{subfigure}[t]{0.485\linewidth}
    \centering
    \begin{tikzpicture}
      \begin{axis}[
        scale only axis,
        width=5.15cm,
        height=2.45cm,
        xmin=0, xmax=185,
        ymin=28.5, ymax=39.8,
        xtick={0,40,80,120,160,180},
        ytick={30,32,34,36,38},
        xlabel={Training step\vphantom{()}},
        ylabel={Mean Val.\ Acc.\ (\%)},
        xlabel style={font=\scriptsize, yshift=2pt},
        ylabel style={font=\scriptsize, yshift=-4pt},
        tick label style={font=\scriptsize},
        axis lines*=left,
        grid=both,
        grid style={dashed, gray!30},
        legend style={
          at={(0.5,1.04)}, anchor=south,
          legend columns=4,
          draw=none, fill=none,
          font=\scriptsize,
          inner sep=0pt,
          /tikz/every even column/.append style={column sep=3pt}
        },
        legend image post style={scale=0.65},
      ]
        \addplot[color=cGrpo, dashed, thick, mark=*, mark size=1.1pt, mark options={solid}] coordinates {
          (0,29.34) (20,33.94) (40,34.28) (60,34.73) (80,34.73)
          (100,34.74) (120,34.20) (140,35.75) (160,36.13) (180,35.72)
        };
        \addplot[color=cOpd, densely dotted, thick, mark=square*, mark size=1.0pt, mark options={solid}] coordinates {
          (0,29.34) (20,35.80) (40,35.98) (60,35.36) (80,35.17)
          (100,36.29) (120,35.73) (140,36.27) (160,35.60) (180,35.80)
        };
        \addplot[color=cMopd, thick, mark=triangle*, mark size=1.3pt] coordinates {
          (0,29.34) (20,36.72) (40,36.67) (60,37.06) (80,37.00)
          (100,37.41) (120,37.09) (140,35.81) (160,37.04) (180,36.87)
        };
        \addplot[color=cMophd, very thick, mark=diamond*, mark size=1.4pt] coordinates {
          (0,29.34) (21,35.62) (42,34.98) (60,35.47) (81,36.55)
          (102,36.48) (120,37.57) (141,37.33) (162,38.21) (180,38.89)
        };
        \legend{GRPO, OPD, MOPD, MOPHD}
      \end{axis}
    \end{tikzpicture}
    \vspace{-4pt}
    \caption{Mean validation accuracy over training.}
    \label{fig:val-curves}
  \end{subfigure}
  \vspace{-2pt}
  \caption{Mix RL runtime and training dynamics: (a) rollout reuse keeps OPHD/MOPHD near GRPO step time, and (b) MOPHD (D) improves steadily to $38.9\%$.}
  \label{fig:mix-rl-plots}
  \vspace{-4pt}
\end{figure}

Figure~\ref{fig:timing-bars} breaks down average Mix RL wall-clock time per step into rollout generation, weight updates, and log-probability scoring, confirming the cost analysis in Section~\ref{sec:cost-est}. Because rollout generation dominates total step time, methods requiring a separately trained teacher and fresh student rollouts (OPD at $2.01\times$, MOPD at $1.99\times$, and SAF-OPD at $2.09\times$) roughly double GRPO's cost, whereas reusing teacher trajectories keeps OPHD (D), OPHD (V+D), and MOPHD (D) within $1.15\times$ to $1.19\times$ of GRPO. Figure~\ref{fig:val-curves} tracks mean validation accuracy across training steps: while GRPO and OPD plateau around $35.7\%$--$35.8\%$ and MOPD levels off near $36.9\%$, MOPHD (D) continues climbing steadily through step 180 to reach $38.9\%$.

\FloatBarrier

\vspace{-5pt}
\subsection{Individual Domains}
\label{sec:results-single}
\enlargethispage{0.8\baselineskip}
\vspace{-3pt}
We next evaluate single-domain training on Instruction Following (Table~\ref{tab:single-domain-if}), Tool-based Search (Table~\ref{tab:single-domain-search}), and Agentic Tool Calling (Table~\ref{tab:single-domain-tau2}); base Qwen3-8B scores in each table come from independent $\mathrm{mean}@4$ runs within each domain harness (within sampling standard error of Table~\ref{tab:mix-rl-results}). Across all three domains, \textbf{OPHD (V+D)} achieves the highest average accuracy of any method while running in $1.19\times$ to $1.24\times$ GRPO's step time (compared to $2.02\times$ to $2.10\times$ for OPD and SAF-OPD).

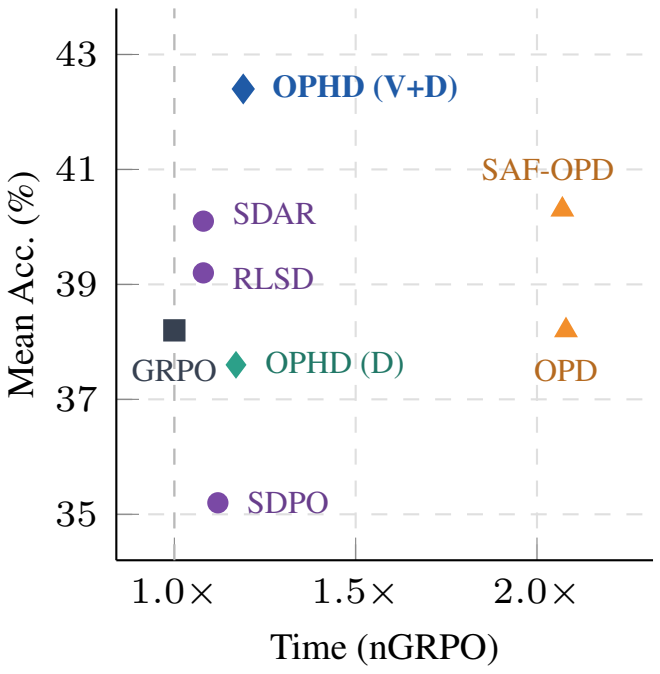
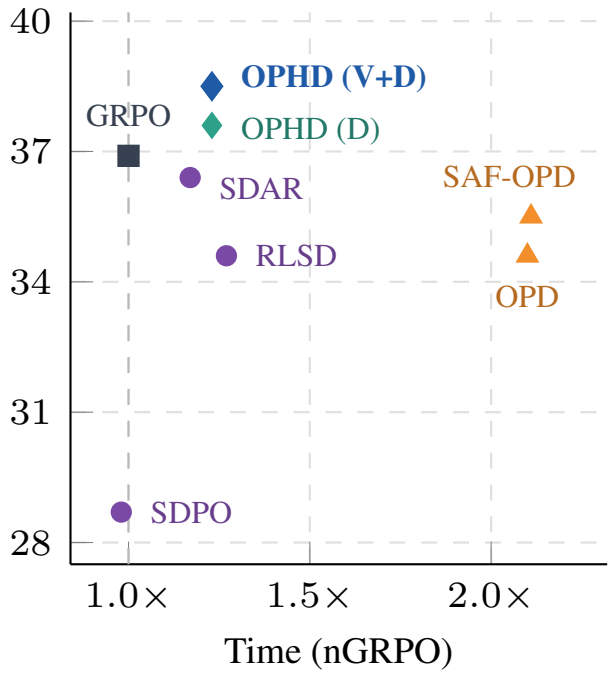
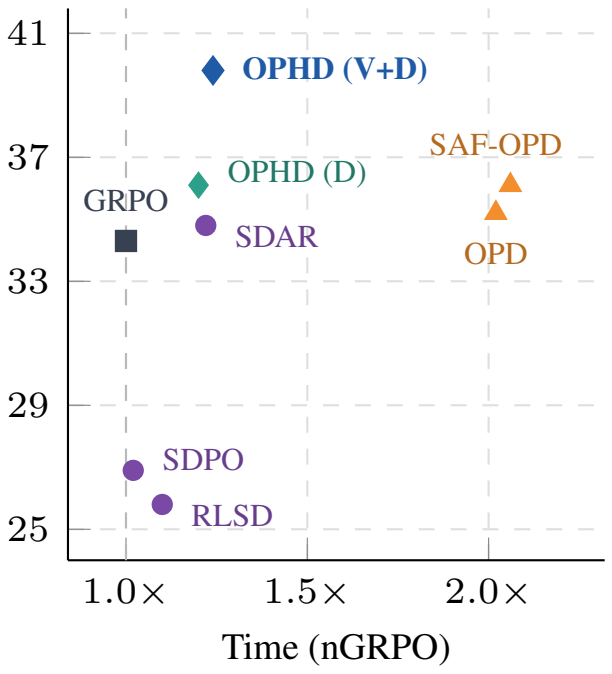
\begin{figure}[!htbp]
  \centering
  \begin{subfigure}[t]{0.355\linewidth}
    \centering
    \begin{tikzpicture}
      \begin{axis}[
        scale only axis, width=3.55cm, height=3.65cm,
        xmin=0.84, xmax=2.32, ymin=34.2, ymax=43.8,
        xtick={1.0,1.5,2.0},
        xticklabels={$1.0\times$,$1.5\times$,$2.0\times$},
        ytick={35,37,39,41,43},
        xlabel={Time (nGRPO)},
        ylabel={Mean Acc.\ (\%)},
        xlabel style={font=\scriptsize, yshift=2pt},
        ylabel style={font=\scriptsize, yshift=-4pt},
        tick label style={font=\scriptsize},
        axis lines*=left, grid=both, grid style={dashed, gray!25},
        clip=false,
      ]
        \draw[dashed, gray!55, thin] (axis cs:1.0,34.2) -- (axis cs:1.0,43.8);
        \addplot[only marks, mark=square*, mark size=1.9pt, color=cGrpo] coordinates {(1.00,38.2)};
        \addplot[only marks, mark=*, mark size=1.8pt, color=cPiSd] coordinates {(1.12,35.2) (1.08,39.2) (1.08,40.1)};
        \addplot[only marks, mark=triangle*, mark size=2.2pt, color=cMopd] coordinates {(2.08,38.2) (2.07,40.3)};
        \addplot[only marks, mark=diamond*, mark size=2.3pt, color=cOphdD] coordinates {(1.17,37.6)};
        \addplot[only marks, mark=diamond*, mark size=2.6pt, color=cOphdVD] coordinates {(1.19,42.4)};
        \node[font=\tiny, anchor=west, xshift=2pt, color=cOphdVD] at (axis cs:1.19,42.4) {\textbf{OPHD (V+D)}};
        \node[font=\tiny, anchor=west, xshift=2pt, yshift=1.5pt, color=cPiSd!85!black] at (axis cs:1.08,40.1) {SDAR};
        \node[font=\tiny, anchor=west, xshift=2pt, yshift=-1pt, color=cPiSd!85!black] at (axis cs:1.08,39.2) {RLSD};
        \node[font=\tiny, anchor=north, yshift=-2pt, color=cGrpo] at (axis cs:1.00,38.2) {GRPO};
        \node[font=\tiny, anchor=west, xshift=2pt, color=cOphdD!75!black] at (axis cs:1.17,37.6) {OPHD (D)};
        \node[font=\tiny, anchor=west, xshift=2pt, color=cPiSd!85!black] at (axis cs:1.12,35.2) {SDPO};
        \node[font=\tiny, anchor=south, yshift=2pt, color=cMopd!75!black] at (axis cs:2.03,40.3) {SAF-OPD};
        \node[font=\tiny, anchor=north, yshift=-2pt, color=cMopd!75!black] at (axis cs:2.08,38.2) {OPD};
      \end{axis}
    \end{tikzpicture}
    \vspace{-4pt}
    \caption{IF (Table~\ref{tab:single-domain-if}).}
    \label{fig:pareto-if}
  \end{subfigure}\hfill
  \begin{subfigure}[t]{0.315\linewidth}
    \centering
    \begin{tikzpicture}
      \begin{axis}[
        scale only axis, width=3.55cm, height=3.65cm,
        xmin=0.84, xmax=2.32, ymin=27.5, ymax=40.2,
        xtick={1.0,1.5,2.0},
        xticklabels={$1.0\times$,$1.5\times$,$2.0\times$},
        ytick={28,31,34,37,40},
        xlabel={Time (nGRPO)},
        xlabel style={font=\scriptsize, yshift=2pt},
        tick label style={font=\scriptsize},
        axis lines*=left, grid=both, grid style={dashed, gray!25},
        clip=false,
      ]
        \draw[dashed, gray!55, thin] (axis cs:1.0,27.5) -- (axis cs:1.0,40.2);
        \addplot[only marks, mark=square*, mark size=1.9pt, color=cGrpo] coordinates {(1.00,36.9)};
        \addplot[only marks, mark=*, mark size=1.8pt, color=cPiSd] coordinates {(0.98,28.7) (1.27,34.6) (1.17,36.4)};
        \addplot[only marks, mark=triangle*, mark size=2.2pt, color=cMopd] coordinates {(2.10,34.6) (2.11,35.5)};
        \addplot[only marks, mark=diamond*, mark size=2.3pt, color=cOphdD] coordinates {(1.23,37.6)};
        \addplot[only marks, mark=diamond*, mark size=2.6pt, color=cOphdVD] coordinates {(1.23,38.5)};
        \node[font=\tiny, anchor=west, xshift=2pt, yshift=1.5pt, color=cOphdVD] at (axis cs:1.23,38.5) {\textbf{OPHD (V+D)}};
        \node[font=\tiny, anchor=west, xshift=2pt, yshift=-1pt, color=cOphdD!75!black] at (axis cs:1.23,37.6) {OPHD (D)};
        \node[font=\tiny, anchor=south, yshift=2pt, color=cGrpo] at (axis cs:1.00,36.9) {GRPO};
        \node[font=\tiny, anchor=west, xshift=2pt, yshift=-2pt, color=cPiSd!85!black] at (axis cs:1.17,36.4) {SDAR};
        \node[font=\tiny, anchor=west, xshift=2pt, color=cPiSd!85!black] at (axis cs:1.27,34.6) {RLSD};
        \node[font=\tiny, anchor=west, xshift=2pt, color=cPiSd!85!black] at (axis cs:0.98,28.7) {SDPO};
        \node[font=\tiny, anchor=south, yshift=2pt, color=cMopd!75!black] at (axis cs:2.05,35.5) {SAF-OPD};
        \node[font=\tiny, anchor=north, yshift=-2pt, color=cMopd!75!black] at (axis cs:2.10,34.6) {OPD};
      \end{axis}
    \end{tikzpicture}
    \vspace{-4pt}
    \caption{Search (Table~\ref{tab:single-domain-search}).}
    \label{fig:pareto-search}
  \end{subfigure}\hfill
  \begin{subfigure}[t]{0.315\linewidth}
    \centering
    \begin{tikzpicture}
      \begin{axis}[
        scale only axis, width=3.55cm, height=3.65cm,
        xmin=0.84, xmax=2.32, ymin=24.0, ymax=41.8,
        xtick={1.0,1.5,2.0},
        xticklabels={$1.0\times$,$1.5\times$,$2.0\times$},
        ytick={25,29,33,37,41},
        xlabel={Time (nGRPO)},
        xlabel style={font=\scriptsize, yshift=2pt},
        tick label style={font=\scriptsize},
        axis lines*=left, grid=both, grid style={dashed, gray!25},
        clip=false,
      ]
        \draw[dashed, gray!55, thin] (axis cs:1.0,24.0) -- (axis cs:1.0,41.8);
        \addplot[only marks, mark=square*, mark size=1.9pt, color=cGrpo] coordinates {(1.00,34.3)};
        \addplot[only marks, mark=*, mark size=1.8pt, color=cPiSd] coordinates {(1.02,26.9) (1.10,25.8) (1.22,34.8)};
        \addplot[only marks, mark=triangle*, mark size=2.2pt, color=cMopd] coordinates {(2.02,35.2) (2.06,36.1)};
        \addplot[only marks, mark=diamond*, mark size=2.3pt, color=cOphdD] coordinates {(1.20,36.1)};
        \addplot[only marks, mark=diamond*, mark size=2.6pt, color=cOphdVD] coordinates {(1.24,39.8)};
        \node[font=\tiny, anchor=west, xshift=2pt, color=cOphdVD] at (axis cs:1.24,39.8) {\textbf{OPHD (V+D)}};
        \node[font=\tiny, anchor=west, xshift=2pt, yshift=2pt, color=cOphdD!75!black] at (axis cs:1.20,36.1) {OPHD (D)};
        \node[font=\tiny, anchor=west, xshift=2pt, yshift=-2pt, color=cPiSd!85!black] at (axis cs:1.22,34.8) {SDAR};
        \node[font=\tiny, anchor=south, yshift=2pt, color=cGrpo] at (axis cs:1.00,34.3) {GRPO};
        \node[font=\tiny, anchor=west, xshift=2pt, yshift=2pt, color=cPiSd!85!black] at (axis cs:1.02,26.9) {SDPO};
        \node[font=\tiny, anchor=west, xshift=2pt, yshift=-2pt, color=cPiSd!85!black] at (axis cs:1.10,25.8) {RLSD};
        \node[font=\tiny, anchor=south, yshift=2pt, color=cMopd!75!black] at (axis cs:2.02,36.1) {SAF-OPD};
        \node[font=\tiny, anchor=north, yshift=-2pt, color=cMopd!75!black] at (axis cs:2.02,35.2) {OPD};
      \end{axis}
    \end{tikzpicture}
    \vspace{-4pt}
    \caption{ATC $\tau^2$ (Table~\ref{tab:single-domain-tau2}).}
    \label{fig:pareto-atc}
  \end{subfigure}
  \vspace{-2pt}
  \caption{Single-domain accuracy vs.\ relative step time (nGRPO) across all three domains (higher and further left is better). OPHD (V+D) leads every domain at $1.19\times$--$1.24\times$ GRPO time, while OPD and SAF-OPD require over $2\times$.}
  \label{fig:pareto-single}
  \vspace{-4pt}
\end{figure}

Figure~\ref{fig:pareto-single} summarizes the single-domain accuracy-versus-compute frontier across all three domains, confirming that OPHD (V+D) consistently dominates the top-left frontier at $1.19\times$--$1.24\times$ GRPO step time while OPD and SAF-OPD cluster above $2\times$. Unlike SAF-OPD \citep{safopd} (separate teacher at $>2\times$ cost), RLSD \citep{rlsd} (reference answers), and SDAR \citep{sdar} (skill libraries and bandit retrieval), OPHD and MOPHD require only the data and verifiers of GRPO.

\calloutbox{Single-Domain Takeaway}{OPHD (V+D) leads all three domains, beating GRPO by $+4.2$ pts on IF ($42.4\%$), $+1.6$ pts on Search ($38.5\%$), and $+5.5$ pts on $\tau^2$-bench ($39.8\%$) at $1.19\times$--$1.24\times$ GRPO step time (vs.\ $>2\times$ for OPD and SAF-OPD).}

\newpage
\paragraph{Instruction Following (Table~\ref{tab:single-domain-if}).}
OPHD (V+D) reaches $42.4\%$ average accuracy, outperforming GRPO ($38.2\%$) by $+4.2$ points, the strongest external baseline SAF-OPD ($40.3\%$) by $+2.1$ points, and the base model ($34.6\%$) by $+7.8$ points, at $1.19\times$ GRPO step time (vs.\ $2.08\times$ for OPD and SAF-OPD). Gains hold both in-domain on Nemotron-IF ($48.1\%$ vs.\ $43.3\%$ GRPO) and out-of-distribution on IFBench ($36.7\%$ vs.\ $33.1\%$). Comparing OPHD (V+D) ($42.4\%$) against OPHD (D) ($37.6\%$) shows that anchoring token shaping to the verifiable outcome advantage is particularly valuable for strict constraint-following tasks.

\begin{table}[!htbp]
  \vspace{-5pt}
  \centering
  \caption{Single-domain instruction following: $\mathrm{mean}@4$ accuracy (\%) and relative step time (nGRPO). Best per column in \textbf{bold}. $^\dagger$Includes GRPO teacher training time.}
  \label{tab:single-domain-if}
  \footnotesize
  \setlength{\tabcolsep}{6pt}
  \renewcommand{\arraystretch}{0.82}
  \begin{tabular}{l cc >{\columncolor{cRowAvg}}c c}
  \toprule
  & \multicolumn{3}{c}{\textbf{Accuracy}} & \textbf{Time} \\
  \cmidrule(lr){2-4} \cmidrule(lr){5-5}
  \textbf{Method} & Nemotron-IF & IFBench & \textbf{Avg} & \textbf{nGRPO} \\
  \midrule
  Qwen3-8B (Thinking)
    & \res{36.9} & \res{32.3} & \davg
    & \tratio{} \\
  \midrule
  \multicolumn{5}{l}{\textit{Baselines}} \\
  GRPO
    & \res{43.3} & \res{33.1} & \davg
    & \tbase{110.9, 16.6, 4.5} \\
  OPD$^\dagger$
    & \res{43.6} & \res{32.7} & \davg
    & \tratio{222.5, 33.6, 18.2} \\
  SDPO
    & \res{38.4} & \res{32.1} & \davg
    & \tratio{114.0, 26.3, 6.9} \\
  SAF-OPD$^\dagger$
    & \res{44.1} & \res{36.5} & \davg
    & \tratio{221.9, 33.4, 18.4} \\
  RLSD
    & \res{45.0} & \res{33.4} & \davg
    & \tratio{113.7, 22.7, 6.5} \\
  SDAR
    & \res{45.9} & \res{34.4} & \davg
    & \tratio{110.3, 20.2, 12.3} \\
  \midrule
  \multicolumn{5}{l}{\textit{Ours}} \\
  OPD advantage$^\dagger$
    & \res{43.9} & \res{35.2} & \davg
    & \tratio{222.7, 33.6, 19.2} \\
  \rowcolor{cRowOurs} OPHD (D)
    & \res{42.1} & \res{33.0} & \davg
    & \tratio{109.3, 32.1, 12.6} \\
  \rowcolor{cRowOurs} OPHD (V+D)
    & \textbf{\res{48.1}} & \textbf{\res{36.7}} & \textbf{\davg}
    & \tratio{112.1, 32.4, 12.4} \\
  \bottomrule
  \end{tabular}
\end{table}
\FloatBarrier

\paragraph{Tool-based Search (Table~\ref{tab:single-domain-search}).}
OPHD (V+D) reaches $38.5\%$ ($+1.6$ over GRPO, $+3.9$ over OPD, $+8.6$ over base) at $1.23\times$ step time (vs.\ $2.10\times$ for OPD), and even OPHD (D) ($37.6\%$) beats every baseline. Gains are strongest on OOD multi-hop QA (PopQA $34.6\%$, 2WikiMultiHopQA $37.1\%$, MuSiQue $15.0\%$), whereas OPD ($34.6\%$), RLSD ($34.6\%$), and SDPO ($28.7\%$) trail GRPO.

\begin{table}[!htbp]
  \centering
  \caption{Single-domain tool-based search: $\mathrm{mean}@4$ accuracy (\%) and relative step time (nGRPO). Best per column in \textbf{bold}. $^\dagger$Includes GRPO teacher training time. $^\S$2-epoch run evaluated at step 100 ($\approx 1$ epoch).}
  \label{tab:single-domain-search}
  \footnotesize
  \setlength{\tabcolsep}{4.2pt}
  \renewcommand{\arraystretch}{0.92}
  \begin{tabular}{l ccccccc >{\columncolor{cRowAvg}}c c}
  \toprule
  & \multicolumn{8}{c}{\textbf{Accuracy}} & \textbf{Time} \\
  \cmidrule(lr){2-9} \cmidrule(lr){10-10}
  \textbf{Method} & NQ & Triv & Pop & Hotp & 2Wk & MuS & Bam & \textbf{Avg} & \textbf{nGRPO} \\
  \midrule
  Qwen3-8B (Thinking)
    & \res{27.0} & \res{57.8} & \res{22.9} & \res{32.0} & \res{18.9} & \res{9.6} & \res{41.4} & \davg
    & \tratio{} \\
  \midrule
  \multicolumn{10}{l}{\textit{Baselines}} \\
  GRPO
    & \res{34.0} & \res{62.1} & \res{30.9} & \res{39.6} & \res{31.6} & \res{14.1} & \res{46.0} & \davg
    & \tbase{89.0, 13.7, 3.8} \\
  OPD$^\dagger$
    & \res{33.4} & \res{61.6} & \res{29.7} & \res{31.8} & \res{31.2} & \res{11.4} & \res{42.8} & \davg
    & \tratio{179.7, 27.4, 16.1} \\
  SDPO
    & \res{26.2} & \res{54.5} & \res{22.9} & \res{31.4} & \res{21.1} & \res{9.2} & \res{35.8} & \davg
    & \tratio{76.8, 20.9, 6.3} \\
  SAF-OPD$^\dagger$
    & \res{34.7} & \res{62.6} & \res{28.7} & \res{33.2} & \res{32.0} & \res{11.0} & \res{46.2} & \davg
    & \tratio{179.9, 27.7, 16.6} \\
  RLSD
    & \res{31.5} & \res{60.1} & \res{30.8} & \res{33.4} & \res{33.3} & \res{11.6} & \res{41.2} & \davg
    & \tratio{108.2, 20.6, 6.4} \\
  SDAR$^\S$
    & \textbf{\res{35.1}} & \res{62.1} & \res{27.8} & \res{36.2} & \res{35.6} & \res{12.5} & \res{45.4} & \davg
    & \tratio{95.5, 18.8, 10.8} \\
  \midrule
  \multicolumn{10}{l}{\textit{Ours}} \\
  OPD advantage$^\dagger$
    & \res{33.8} & \res{62.7} & \res{30.3} & \textbf{\res{40.8}} & \res{31.1} & \res{13.3} & \res{43.0} & \davg
    & \tratio{179.8, 27.5, 16.4} \\
  \rowcolor{cRowOurs} OPHD (D)
    & \res{32.0} & \res{63.7} & \res{32.8} & \res{38.9} & \res{35.7} & \res{13.3} & \textbf{\res{47.0}} & \davg
    & \tratio{91.5, 28.2, 11.2} \\
  \rowcolor{cRowOurs} OPHD (V+D)
    & \res{32.6} & \textbf{\res{64.1}} & \textbf{\res{34.6}} & \res{39.8} & \textbf{\res{37.1}} & \textbf{\res{15.0}} & \res{46.0} & \textbf{\davg}
    & \tratio{92.0, 28.1, 11.1} \\
  \bottomrule
  \end{tabular}
\end{table}
\FloatBarrier

\paragraph{Agentic Tool Calling (Table~\ref{tab:single-domain-tau2}).}
Our largest single-domain gain appears on the longest-horizon task: OPHD (V+D) reaches $39.8\%$ ($+5.5$ over GRPO, $+3.7$ over SAF-OPD, $+15.8$ over base) at $1.24\times$ step time (vs.\ $2.02\times$--$2.06\times$ for OPD/SAF-OPD), lifting both AReaL-$\tau^2$ ($51.5\%$) and $\tau^2$-bench Airline ($50.5\%$), Retail ($37.7\%$), and Telecom ($19.5\%$). OPHD (D) ($36.1\%$, $1.20\times$) matches SAF-OPD at much lower cost, while SDPO ($26.9\%$) and RLSD ($25.8\%$) drop sharply below GRPO.

\begin{table}[!htbp]
  \vspace{-5pt}
  \centering
  \caption{Single-domain agentic tool calling ($\tau^2$): $\mathrm{mean}@4$ accuracy (\%) and relative step time (nGRPO). Best per column in \textbf{bold}. $^\dagger$Includes GRPO teacher training time.}
  \label{tab:single-domain-tau2}
  \footnotesize
  \setlength{\tabcolsep}{5.5pt}
  \renewcommand{\arraystretch}{0.82}
  \begin{tabular}{l cccc >{\columncolor{cRowAvg}}c c}
  \toprule
  & \multicolumn{5}{c}{\textbf{Accuracy}} & \textbf{Time} \\
  \cmidrule(lr){2-6} \cmidrule(lr){7-7}
  \textbf{Method} & AReaL-$\tau^2$ & Airline & Retail & Telecom & \textbf{Avg} & \textbf{nGRPO} \\
  \midrule
  Qwen3-8B (Thinking)
    & \res{31.5} & \res{30.0} & \res{23.2} & \res{11.2} & \davg
    & \tratio{} \\
  \midrule
  \multicolumn{7}{l}{\textit{Baselines}} \\
  GRPO
    & \res{45.8} & \res{43.0} & \res{31.8} & \res{16.7} & \davg
    & \tbase{480.0, 58.2, 17.4} \\
  OPD$^\dagger$
    & \res{45.5} & \res{45.0} & \res{34.0} & \res{16.4} & \davg
    & \tratio{948.0, 114.2, 58.0} \\
  SDPO
    & \res{38.5} & \res{24.5} & \res{27.6} & \res{16.9} & \davg
    & \tratio{459.5, 80.6, 26.2} \\
  SAF-OPD$^\dagger$
    & \res{45.5} & \res{45.5} & \res{34.9} & \res{18.4} & \davg
    & \tratio{969.1, 117.2, 60.3} \\
  RLSD
    & \res{29.2} & \res{31.5} & \res{27.9} & \res{14.5} & \davg
    & \tratio{505.5, 81.2, 26.1} \\
  SDAR
    & \res{38.0} & \res{41.0} & \textbf{\res{37.9}} & \textbf{\res{22.4}} & \davg
    & \tratio{540.2, 91.1, 46.2} \\
  \midrule
  \multicolumn{7}{l}{\textit{Ours}} \\
  OPD advantage$^\dagger$
    & \res{46.2} & \res{43.0} & \res{32.0} & \res{16.4} & \davg
    & \tratio{949.4, 114.0, 58.6} \\
  \rowcolor{cRowOurs} OPHD (D)
    & \res{47.8} & \res{41.0} & \res{36.0} & \res{19.5} & \davg
    & \tratio{501.6, 113.7, 51.1} \\
  \rowcolor{cRowOurs} OPHD (V+D)
    & \textbf{\res{51.5}} & \textbf{\res{50.5}} & \res{37.7} & \res{19.5} & \textbf{\davg}
    & \tratio{508.3, 126.6, 56.7} \\
  \bottomrule
  \end{tabular}
\end{table}
\FloatBarrier

\paragraph{Bounded score isolation.}
Fixed-teacher OPD advantage isolates our bounded score $D_{i,t}$, improving over OPD by $+1.4$ points on IF and $+1.8$ on Search (with $-0.8$ on ATC); adding look-ahead replay and verifier shaping in OPHD (V+D) adds a further $+2.8$, $+2.1$, and $+5.4$ points at nearly half the step time.

\FloatBarrier
\vspace{-6pt}
\section{Discussion}
\enlargethispage{0.8\baselineskip}
\vspace{-4pt}

To understand why OPHD and MOPHD perform well and test potential failure modes of off-policy self-distillation, we examine three questions: whether hindsight distillation suppresses epistemic uncertainty during thinking (Section~\ref{sec:disc-epistemic}), whether replaying off-policy teacher trajectories causes out-of-domain forgetting (Section~\ref{sec:disc-forgetting}), and which algorithmic components drive OPHD's gains (Section~\ref{sec:disc-ablations}).

\vspace{-5pt}
\subsection{Epistemic Uncertainty}
\label{sec:disc-epistemic}
\vspace{-3pt}
Recent analyses show that privileged-information (PI) self-distillation degrades thinking models by suppressing \emph{epistemic verbalization}: words and phrases expressing uncertainty, hesitation, backtracking, or verification (such as ``Wait'' or ``let me double-check'') during chain-of-thought reasoning \citep{reasoning_degrades,kaur2026rethinking,privilegedbutbiased2026}. Because a PI teacher already sees a hint or reference solution in its prompt, it assigns much lower probability to these exploratory self-correction tokens at high-entropy branching points; those tokens then incur the largest student-teacher divergence and get penalized, producing over-confident policies that cut exploration short on hard and out-of-distribution tasks.

In OPHD and MOPHD, teacher and student share the exact same input prefix without answer hints, deriving hindsight solely from GRPO weight updates rather than prompt-level certainty. Table~\ref{tab:epistemic-density} reports epistemic marker frequency per 1{,}000 thinking tokens: across all four settings, we find no suppression, with OPHD consistently increasing marker density over GRPO (statistically significant on IF at $+2.10$, Search at $+3.72$, and $\tau^2$ at $+0.82$, and positive on Mixed at $+0.98$, with gains varying across marker categories and tasks). Weight-update hindsight thus preserves the exploratory deliberation that long-horizon thinking requires.

\begin{table}[!htbp]
 \vspace{-6pt}
 \centering
 \caption{Epistemic markers per 1k thinking tokens ($^{*}$MOPHD (D)). \textbf{Left:} GRPO vs.\ OPHD (D). \textbf{Right:} $\Delta$ with 95\% CI.}
 \label{tab:epistemic-density}
 \begin{minipage}[c]{0.49\textwidth}
  \centering
  \footnotesize
  \setlength{\tabcolsep}{3pt}
  \renewcommand{\arraystretch}{0.80}
  \resizebox{\linewidth}{!}{%
  \begin{tabular}{l cc c}
  \toprule
  \textbf{Task} & \textbf{GRPO} & \textbf{OPHD (D)} & \begin{tabular}[c]{@{}c@{}}\textbf{$\Delta$ vs.\ GRPO}\\ \textbf{[95\% CI]}\end{tabular} \\
  \midrule
  IF          & 13.47 & 15.57 & $+2.10$ [0.90, 3.36] \\
  Search      & 24.93 & 28.65 & $+3.72$ [2.30, 6.07] \\
  $\tau^2$    & 21.18 & 22.00 & $+0.82$ [0.56, 1.09] \\
  Mixed$^{*}$ & 17.29 & 18.27 & $+0.98$ [$-0.17$, 2.46] \\
  \bottomrule
  \end{tabular}%
  }
 \end{minipage}\hfill
 \begin{minipage}[c]{0.48\textwidth}
  \centering
  \begin{tikzpicture}
    \begin{axis}[
      scale only axis,
      width=5.15cm,
      height=1.55cm,
      xmin=-1.2, xmax=6.6,
      ymin=-0.65, ymax=3.65,
      ytick={0,1,2,3},
      yticklabels={IF, Search, $\tau^2$, Mixed$^{*}$},
      y dir=reverse,
      xtick={-1,0,2,4,6},
      xlabel={$\Delta$ markers / 1k tokens (95\% CI)},
      xlabel style={font=\scriptsize, yshift=2pt},
      tick label style={font=\scriptsize},
      axis lines*=left,
      xmajorgrids=true,
      grid style={dashed, gray!25},
    ]
      \fill[cMophd!7] (axis cs:-1.2,-0.65) rectangle (axis cs:0,3.65);
      \fill[cPos!7] (axis cs:0,-0.65) rectangle (axis cs:6.6,3.65);
      \draw[dashed, black!70, thick] (axis cs:0,-0.65) -- (axis cs:0,3.65);
      \draw[very thick, cOphdVD] (axis cs:0.90,0) -- (axis cs:3.36,0);
      \draw[thick, cOphdVD] (axis cs:0.90,-0.14) -- (axis cs:0.90,0.14);
      \draw[thick, cOphdVD] (axis cs:3.36,-0.14) -- (axis cs:3.36,0.14);
      \draw[very thick, cOphdVD] (axis cs:2.30,1) -- (axis cs:6.07,1);
      \draw[thick, cOphdVD] (axis cs:2.30,0.86) -- (axis cs:2.30,1.14);
      \draw[thick, cOphdVD] (axis cs:6.07,0.86) -- (axis cs:6.07,1.14);
      \draw[very thick, cOphdVD] (axis cs:0.56,2) -- (axis cs:1.09,2);
      \draw[thick, cOphdVD] (axis cs:0.56,1.86) -- (axis cs:0.56,2.14);
      \draw[thick, cOphdVD] (axis cs:1.09,1.86) -- (axis cs:1.09,2.14);
      \draw[very thick, cMophd] (axis cs:-0.17,3) -- (axis cs:2.46,3);
      \draw[thick, cMophd] (axis cs:-0.17,2.86) -- (axis cs:-0.17,3.14);
      \draw[thick, cMophd] (axis cs:2.46,2.86) -- (axis cs:2.46,3.14);
      \addplot[only marks, mark=*, mark size=2.1pt, color=cOphdVD] coordinates {(2.10,0) (3.72,1) (0.82,2)};
      \addplot[only marks, mark=diamond*, mark size=2.5pt, color=cMophd] coordinates {(0.98,3)};
      \node[font=\tiny, color=cPos!80!black, anchor=south east] at (axis cs:6.48,3.52) {Preserved / increased};
    \end{axis}
  \end{tikzpicture}
 \end{minipage}
\end{table}

\clearpage
\subsection{Does Being Off-Policy Lead to Forgetting?}
\label{sec:disc-forgetting}
Because OPHD and MOPHD train the student on off-policy teacher trajectories, we test whether replay causes forgetting outside the training domains by evaluating the final Mix RL checkpoints (GRPO, MOPD, MOPHD (D)) against base Qwen3-8B across three unseen domains: \textbf{General QA} (300-sample MMLU-Pro \citep{mmlupro2024}, GPQA-Diamond \citep{gpqa2023}, SciKnowEval \citep{feng2024sciknoweval}), \textbf{Math} (AIME24 \citep{aime2024}, AIME25 \citep{aime2025}, OlympiadBench \citep{olympiadbench2024}, 300-sample DAPO-Math-17k \citep{dapo2025,dapomathprocessed2025}), and \textbf{Code} (MBPP+ \citep{mbpp2021,evalplus2023}, HumanEval+ \citep{humaneval2021,evalplus2023}, CodeElo \citep{codeelo2025}, LiveCodeBench v6 \citep{lcb2025}, 300-sample Codeforces \citep{codeforcesdata2025}).

Table~\ref{tab:out-of-domain} shows that all three Mix RL methods dip comparably on General QA ($60.3\%$--$61.0\%$ vs.\ $62.9\%$ base, with MOPHD (D) leading MMLU-Pro at $69.2\%$), while improving strongly on Math and Code despite never training on either: MOPHD (D) leads Math ($71.3\%$ vs.\ $63.4\%$ base, $68.3\%$ AIME25) and gains $+8.0$ points on Code ($55.6\%$), confirming no notable forgetting beyond on-policy GRPO or MOPD.

\begin{table}[!htbp]
 \vspace{-4pt}
 \centering
 \caption{Out-of-domain retention on General QA, Math, and Code. \textbf{Left:} accuracy (\%); best Mix RL per row in \textbf{bold}. \textbf{Right:} domain-average $\Delta$ (pts vs.\ base).}
 \label{tab:out-of-domain}
 \begin{minipage}[c]{0.62\textwidth}
  \centering
  \footnotesize
  \setlength{\tabcolsep}{2.8pt}
  \renewcommand{\arraystretch}{0.88}
  \begin{tabular}{ll c ccc}
  \toprule
  & & & \multicolumn{3}{c}{\textbf{Mix RL}} \\
  \cmidrule(lr){4-6}
  \textbf{Domain} & \textbf{Dataset} & \textbf{Qwen3-8B} & \textbf{GRPO} & \textbf{MOPD} & \textbf{MOPHD (D)} \\
  \midrule
  \multirow{4}{*}{General QA}
    & MMLU-Pro    & 70.2 & 67.3 & 67.5 & \textbf{69.2} \\
    & GPQA-D      & 59.5 & 58.1 & \textbf{58.9} & 56.3 \\
    & SciKnowEval & 59.0 & \textbf{57.4} & 56.0 & 55.5 \\
    & \cellcolor{cRowAvg}\textbf{Avg} & \cellcolor{cRowAvg}62.9 & \cellcolor{cRowAvg}\textbf{61.0} & \cellcolor{cRowAvg}60.8 & \cellcolor{cRowAvg}60.3 \\
  \midrule
  \multirow{5}{*}{Math}
    & DAPO        & 79.1 & \textbf{86.9} & 86.1 & 86.2 \\
    & AIME24      & 67.5 & 71.7 & \textbf{74.2} & \textbf{74.2} \\
    & AIME25      & 53.3 & 65.8 & 65.8 & \textbf{68.3} \\
    & Olympiad    & 53.6 & \textbf{56.8} & \textbf{56.8} & 56.6 \\
    & \cellcolor{cRowAvg}\textbf{Avg} & \cellcolor{cRowAvg}63.4 & \cellcolor{cRowAvg}70.3 & \cellcolor{cRowAvg}70.7 & \cellcolor{cRowAvg}\textbf{71.3} \\
  \midrule
  \multirow{6}{*}{Code}
    & Codeforces  & 24.5 & 34.3 & 34.5 & \textbf{35.5} \\
    & MBPP+       & 59.3 & \textbf{64.9} & 64.6 & 59.1 \\
    & HumanEval+  & 80.5 & \textbf{80.1} & 79.9 & 78.8 \\
    & CodeElo     & 23.8 & 34.3 & \textbf{34.9} & \textbf{34.9} \\
    & LCBv6       & 50.0 & 70.1 & \textbf{70.4} & 69.6 \\
    & \cellcolor{cRowAvg}\textbf{Avg} & \cellcolor{cRowAvg}47.6 & \cellcolor{cRowAvg}\textbf{56.9} & \cellcolor{cRowAvg}56.8 & \cellcolor{cRowAvg}55.6 \\
  \bottomrule
  \end{tabular}
 \end{minipage}\hfill
 \begin{minipage}[c]{0.36\textwidth}
  \centering
  \begin{tikzpicture}
    \begin{axis}[
      ybar,
      scale only axis,
      width=3.85cm,
      height=4.20cm,
      bar width=6.5pt,
      enlarge x limits=0.25,
      ymin=-3.6, ymax=10.4,
      ytick={-3,0,3,6,9},
      ylabel={$\Delta$ vs.\ Qwen3-8B (pts)},
      ylabel style={font=\scriptsize, yshift=-4pt},
      symbolic x coords={Gen.\ QA, Math, Code},
      xtick=data,
      tick label style={font=\scriptsize},
      axis lines*=left,
      ymajorgrids=true,
      grid style={dashed, gray!25},
      extra y ticks={0},
      extra y tick labels={},
      extra y tick style={grid=major, grid style={solid, black!55, thin}},
      legend style={
        at={(0.5,1.03)}, anchor=south,
        legend columns=3, draw=none, fill=none,
        font=\tiny,
        /tikz/every even column/.append style={column sep=3pt}
      },
      legend image code/.code={%
        \draw[#1, draw=none] (0cm,-0.06cm) rectangle (0.18cm,0.08cm);
      },
    ]
      \addplot[fill=cGrpo, draw=none] coordinates {(Gen.\ QA,-1.9) (Math,6.9) (Code,9.3)};
      \addplot[fill=cMopd!85, draw=none] coordinates {(Gen.\ QA,-2.1) (Math,7.3) (Code,9.2)};
      \addplot[fill=cMophd!90, draw=none] coordinates {(Gen.\ QA,-2.6) (Math,7.9) (Code,8.0)};
      \legend{GRPO, MOPD, MOPHD (D)}
    \end{axis}
  \end{tikzpicture}
 \end{minipage}
\end{table}

\FloatBarrier
\subsection{Ablations}
\label{sec:disc-ablations}
To isolate the distillation signal directly without the outcome-reward term, we conduct all ablations starting from distillation-only OPHD (D) as the base configuration and summarize the results in Table~\ref{tab:ablations} and Figure~\ref{fig:ablation-plots}.

\begin{table}[!htbp]
 \centering
 \caption{Ablation studies on OPHD (D): (a) component ablations on Search (mean accuracy across 7 Search-QA datasets), (b) GRPO reward correlation and gradient cosine similarity for the Gap/Learning decomposition on Search, and (c) look-ahead window size on IF and Search (\emph{Full}: one window spanning all of training). Best accuracy per column is in \textbf{bold}.}
 \label{tab:ablations}
 \footnotesize
 \setlength{\tabcolsep}{3.5pt}
 \renewcommand{\arraystretch}{0.92}
 \begin{subtable}[t]{0.35\textwidth}
  \centering
  \caption{Component ablations (Search).}
  \label{tab:ablations-main}
  \vspace{-2pt}
  \begin{tabular}{l c}
  \toprule
  \textbf{Variant} & \textbf{Search} \\
  \midrule
  Qwen3-8B          & \dmean{27.0, 57.8, 22.9, 32.0, 18.9, 9.6, 41.4} \\
  \midrule
  Sign              & \dmean{0.0, 0.0, 0.0, 0.0, 0.0, 0.0, 0.0} \\
  Shuffle           & \dmean{27.4, 56.5, 25.3, 34.9, 20.7, 10.3, 43.0} \\
  OPHD Gap          & \dmean{33.8, 64.1, 31.8, 39.5, 32.2, 12.3, 45.6} \\
  OPHD Learning     & \dmean{32.8, 59.8, 29.9, 36.9, 34.6, 9.0, 40.6} \\
  On-Policy Student & \dmean{31.1, 63.7, 33.4, 38.9, 34.0, 14.3, 44.6} \\
  \midrule
  \rowcolor{cRowOurs} OPHD (D)          & \textbf{\dmean{32.0, 63.7, 32.8, 38.9, 35.7, 13.3, 47.0}} \\
  \bottomrule
  \end{tabular}
 \end{subtable}\hfill
 \begin{subtable}[t]{0.33\textwidth}
  \centering
  \caption{GRPO alignment (Search).}
  \label{tab:ablation-psi}
  \vspace{-2pt}
  \begin{tabular}{l cc}
  \toprule
  \textbf{Variant} & $\mathrm{corr}_m$ & $\cos_m$ \\
  \midrule
  OPHD (D)      & 0.707    & 0.424 \\
  OPHD Gap      & $-0.006$ & 0.231 \\
  OPHD Learning & 0.830    & 0.446 \\
  \bottomrule
  \end{tabular}
 \end{subtable}\hfill
 \begin{subtable}[t]{0.30\textwidth}
  \centering
  \caption{Window size.}
  \label{tab:ablations-window}
  \vspace{-2pt}
  \begin{tabular}{l cc}
  \toprule
  \textbf{Variant} & \textbf{IF} & \textbf{Search} \\
  \midrule
  Window 1    & \dmean{38.80, 36.08} & \dmean{35.74, 66.02, 30.47, 43.36, 33.40, 16.02, 43.80} \\
  Window 8    & \textbf{\dmean{42.18, 33.00}} & \dmean{32.03, 63.67, 32.81, 38.87, 35.74, 13.28, 47.00} \\
  Window 24   & \dmean{38.00, 35.75} & \dmean{35.74, 63.87, 29.30, 42.38, 34.18, 13.48, 44.80} \\
  Window Full & \dmean{40.45, 32.75} & \textbf{\dmean{35.94, 63.67, 29.88, 44.14, 37.30, 14.06, 47.20}} \\
  \bottomrule
  \end{tabular}
 \end{subtable}
\end{table}

\subsubsection{Shuffle and Sign}
Because OPHD (D) trains purely on bounded token scores $D_{i,t}$ over replayed teacher rollouts without explicit outcome rewards, a natural question is whether its gains come from genuine per-token credit assignment rather than trajectory replay or undirected regularization. To test this directly, we run two controlled perturbations on Search (Table~\ref{tab:ablations-main} and Figure~\ref{fig:ablation-bars}). \emph{Shuffle} preserves the exact multiset of distillation scores within each trajectory (and thus its sequence-level mean and variance) while randomly permuting them across token positions. \emph{Sign} preserves every token position intact but negates the score to $-D_{i,t}$.

Reversing the sign causes complete model collapse ($0.0\%$ accuracy across all seven Search benchmarks), confirming that the direction of the look-ahead probability shift carries a strong, coherent learning signal. Shuffling avoids collapse because positive and negative scores largely cancel when decoupled from their positions; small gains on some individual Search datasets are offset by drops on others, leaving average accuracy ($31.2\%$) close to the base model ($29.9\%$) compared to $37.6\%$ for OPHD (D). Both token-level localization and sign direction are therefore essential to OPHD's effectiveness, aligning with the qualitative training logs in Appendix~\ref{app:token-credit} (Figure~\ref{fig:token-credit}), where non-zero hindsight credit concentrates sharply on decisive tool calls and answer tokens while leaving routine actions untouched.

\subsubsection{Window Size}
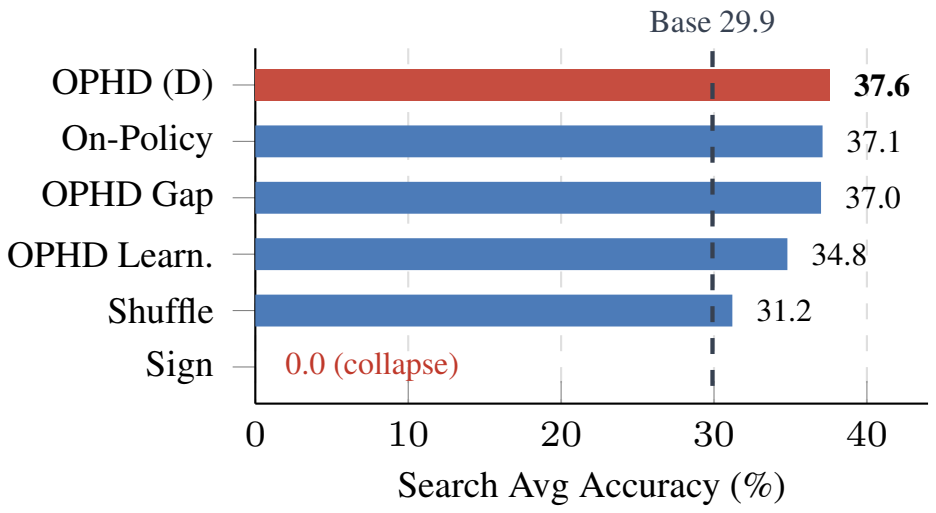
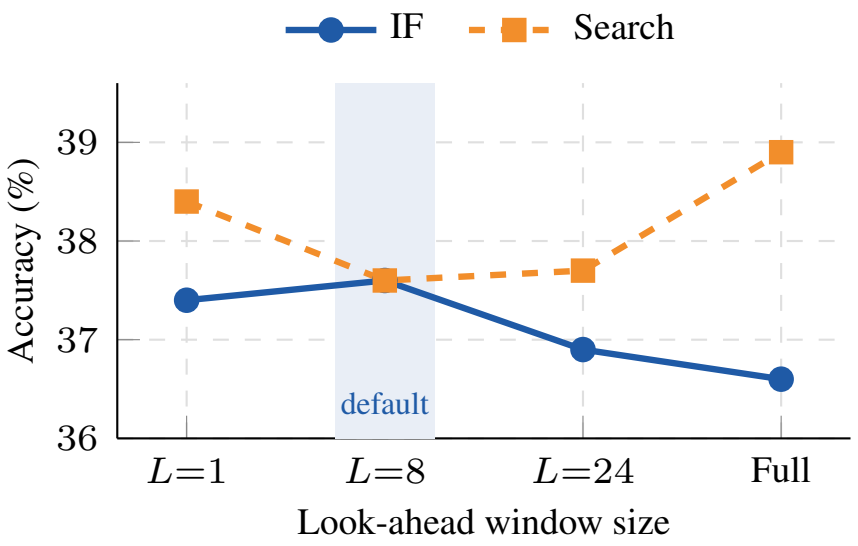
\begin{figure}[!htbp]
  \centering
  \begin{subfigure}[t]{0.50\linewidth}
    \centering
    \begin{tikzpicture}
      \begin{axis}[
        xbar,
        scale only axis,
        width=4.45cm,
        height=2.35cm,
        bar width=6.0pt,
        xmin=0, xmax=44,
        xtick={0,10,20,30,40},
        xlabel={Search Avg Accuracy (\%)},
        xlabel style={font=\scriptsize, yshift=2pt},
        tick label style={font=\scriptsize},
        ytick={0,1,2,3,4,5},
        yticklabels={OPHD (D), On-Policy, OPHD Gap, OPHD Learn., Shuffle, Sign},
        y dir=reverse,
        ymin=-0.65, ymax=5.65,
        axis lines*=left,
        xmajorgrids=true,
        grid style={dashed, gray!25},
        clip=false,
      ]
        \addplot[fill=cOphdVD!80, draw=none, bar shift=0pt] coordinates {
          (37.1,1) (37.0,2) (34.8,3) (31.2,4) (0.0,5)
        };
        \addplot[fill=cMophd!90, draw=none, bar shift=0pt] coordinates {(37.6,0)};
        \draw[dashed, cGrpo, thick] (axis cs:29.9,-0.6) -- (axis cs:29.9,5.6);
        \node[font=\tiny, anchor=south, color=cGrpo] at (axis cs:29.9,-0.6) {Base 29.9};
        \node[font=\tiny, anchor=west, xshift=1pt] at (axis cs:37.6,0) {\textbf{37.6}};
        \node[font=\tiny, anchor=west, xshift=1pt] at (axis cs:37.1,1) {37.1};
        \node[font=\tiny, anchor=west, xshift=1pt] at (axis cs:37.0,2) {37.0};
        \node[font=\tiny, anchor=west, xshift=1pt] at (axis cs:34.8,3) {34.8};
        \node[font=\tiny, anchor=west, xshift=1pt] at (axis cs:31.2,4) {31.2};
        \node[font=\tiny, anchor=west, xshift=1pt, color=cMophd] at (axis cs:0.4,5) {0.0 (collapse)};
      \end{axis}
    \end{tikzpicture}
    \vspace{-4pt}
    \caption{Component ablations on Search.}
    \label{fig:ablation-bars}
  \end{subfigure}\hfill
  \begin{subfigure}[t]{0.47\linewidth}
    \centering
    \begin{tikzpicture}
      \begin{axis}[
        scale only axis,
        width=4.85cm,
        height=2.35cm,
        xmin=-0.35, xmax=3.35,
        ymin=36.0, ymax=39.6,
        xtick={0,1,2,3},
        xticklabels={$L{=}1$,$L{=}8$,$L{=}24$,Full},
        ytick={36,37,38,39},
        xlabel={Look-ahead window size\vphantom{()}},
        ylabel={Accuracy (\%)},
        xlabel style={font=\scriptsize, yshift=2pt},
        ylabel style={font=\scriptsize, yshift=-4pt},
        tick label style={font=\scriptsize},
        axis lines*=left,
        grid=both,
        grid style={dashed, gray!25},
        legend style={
          at={(0.5,1.04)}, anchor=south,
          legend columns=2, draw=none, fill=none,
          font=\scriptsize,
          /tikz/every even column/.append style={column sep=6pt}
        },
      ]
        \fill[cOphdVD!10] (axis cs:0.75,36.0) rectangle (axis cs:1.25,39.6);
        \addplot[color=cOphdVD, very thick, mark=*, mark size=1.8pt] coordinates {
          (0,37.4) (1,37.6) (2,36.9) (3,36.6)
        };
        \addplot[color=cMopd, very thick, dashed, mark=square*, mark size=1.7pt, mark options={solid}] coordinates {
          (0,38.4) (1,37.6) (2,37.7) (3,38.9)
        };
        \node[font=\tiny, color=cOphdVD, anchor=south] at (axis cs:1,36.05) {default};
        \legend{IF, Search}
      \end{axis}
    \end{tikzpicture}
    \vspace{-4pt}
    \caption{Look-ahead window size sweep.}
    \label{fig:ablation-window}
  \end{subfigure}
  \vspace{-2pt}
  \caption{Visual summary of OPHD (D) ablations from Table~\ref{tab:ablations}: (a) component ablations on Search relative to base Qwen3-8B, and (b) IF vs.\ Search accuracy across look-ahead window sizes.}
  \label{fig:ablation-plots}
\end{figure}

We vary the teacher look-ahead window across $L \in \{1, 8, 24\}$ steps as well as \emph{Full} (a single window spanning the entire training run, using the final GRPO teacher to score all replayed trajectories) on both IF and Search (Table~\ref{tab:ablations-window} and Figure~\ref{fig:ablation-window}). Search is relatively robust across window sizes, with both very short ($L = 1$, $38.4\%$) and full-run (\emph{Full}, $38.9\%$) windows performing strongly, whereas IF peaks at $L = 8$ ($37.6\%$) and degrades at larger windows ($L = 24$ at $36.9\%$, \emph{Full} at $36.6\%$). Balancing accuracy across both domains without requiring a full separate teacher pass prior to student updates, we adopt $L = 8$ as our default look-ahead window throughout the main experiments.

\subsubsection{On-Policy Student}
We also test an \emph{On-Policy Student} ablation in which the student generates fresh trajectories rather than replaying the teacher's rollouts, while still receiving token scores from the same frozen look-ahead teacher $\pi_T^{(L)}$. On Search (Table~\ref{tab:ablations-main}), generating fresh student rollouts performs slightly worse than replaying the teacher's trajectories ($37.1\%$ vs.\ $37.6\%$, a gap of $0.4$ points before rounding), while doubling rollout generation cost. A likely reason is that $\pi_T^{(L)}$ has just updated with GRPO on those exact buffered trajectories, giving it sharper, more targeted hindsight on the replayed tokens than on freshly sampled student rollouts it never trained on. Off-policy trajectory replay therefore not only delivers OPHD's core compute savings, but could also strengthen the hindsight supervision itself.

\subsubsection{Gap and Learning}
Finally, by adding and subtracting the log-probabilities of the generating teacher $\pi^b_T$, the raw hindsight signal $\psi_{i,t}$ in Eq.~\ref{eq:psi} decomposes into two interpretable terms:
\begin{equation}
    \label{eq:psi-decomp}
    \psi_{i,t} = \underbrace{\log \pi^{(L)}_T(y^{(i)}_t \mid h_{i,t}) - \log \pi^{b}_T(y^{(i)}_t \mid h_{i,t})}_{\text{Learning}} + \underbrace{\log \pi^{b}_T(y^{(i)}_t \mid h_{i,t}) - \log \pi^b_S(y^{(i)}_t \mid h_{i,t})}_{\text{Gap}}.
\end{equation}
The \emph{Learning} term captures how the teacher's probabilities shifted after additional GRPO updates within the window, while the \emph{Gap} term captures how the student currently differs from the teacher checkpoint that generated the rollout. Training on each term alone reveals a striking pattern (Table~\ref{tab:ablations-main}): the Gap-only variant ($37.0\%$) substantially outperforms the Learning-only variant ($34.8\%$), while combining both in full OPHD (D) reaches $37.6\%$.

To understand this further, we measure the average Pearson correlation between sequence-summed advantages and broadcast GRPO advantages over generated tokens ($\mathrm{corr}_m$) alongside the average cosine similarity between policy gradients ($\cos_m$) across training steps:
\begin{equation}
    \label{eq:corr-cos}
    \mathrm{corr}_{m} = \mathrm{Corr}\!\left(\sum_t m_{i,t} A_i,\; \sum_t m_{i,t} D^{m}_{i,t}\right), \qquad \cos_{m} = \frac{\nabla_\theta \mathcal{L}_{\text{GRPO}} \cdot \nabla_\theta \mathcal{L}_{m}}{\|\nabla_\theta \mathcal{L}_{\text{GRPO}}\|\,\|\nabla_\theta \mathcal{L}_{m}\|},
\end{equation}
where $m$ indexes the training variant. As shown in Table~\ref{tab:ablation-psi}, Learning-only exhibits the highest raw correlation with GRPO advantages ($0.830$) and slightly higher gradient alignment ($0.446$) than OPHD (D) ($0.424$), yet yields weaker final validation accuracy. Gap-only has near-zero raw reward correlation ($-0.006$), yet maintains positive gradient alignment ($0.231$) and gains $+2.2$ points over Learning-only. Together, these results indicate that tracking the evolving teacher distribution across windows (\emph{Gap}) and incorporating fresh look-ahead updates (\emph{Learning}) provide complementary supervision.

\FloatBarrier
\section{Conclusion}

We introduced \textbf{Off-Policy Hindsight Distillation (OPHD)} and its multi-domain extension \textbf{MOPHD}, a self-distillation framework that turns sparse GRPO outcome rewards into dense per-token supervision without a pre-trained teacher, a value network, or extra student rollouts. Within each look-ahead window, an online GRPO teacher trains ahead and freezes its window-end checkpoint to score its own trajectories under the exact same input prefix, while the student replays those batches in order with off-policy importance weighting and a clipped, normalized token advantage (optionally shaped with the GRPO outcome). Evaluated in thinking mode on Qwen3-8B across instruction following, multi-turn search QA, and $\tau^2$-bench, verifier-shaped OPHD achieves the highest accuracy in every single-domain run and distillation-only MOPHD leads mixed-domain training, outperforming GRPO, OPD, MOPD, and self-distillation baselines at $1.15\times$ to $1.24\times$ GRPO's step time (compared to roughly $2\times$ for OPD and MOPD). Our analyses further confirm that off-policy replay avoids out-of-domain forgetting on math, code, and general QA and preserves epistemic uncertainty markers during thinking.

\paragraph{Limitations and future work.}
Our experiments evaluate a single 8B thinking model with one seed per run on binary verifiable tasks, and require holding an online teacher checkpoint alongside the student during window updates. In future work, we plan to combine hindsight replay with rubric-based or generative reward models and explore adaptive look-ahead windows.

\clearpage
\bibliographystyle{plainnat}
\bibliography{references}

\clearpage


\appendix
\section{Full Mixed-Domain RL Results}
\label{app:mix-rl-full}

Table~\ref{tab:mix-rl-results-full} provides the complete per-dataset accuracy breakdown underlying the domain averages in Table~\ref{tab:mix-rl-results}, covering all 13 validation benchmarks across Instruction Following (Nemotron-IF, IFBench), Tool-based Search (NQ, TriviaQA, PopQA, HotpotQA, 2WikiMultiHopQA, MuSiQue, Bamboogle), and Agentic Tool Call (held-out AReaL-$\tau^2$, Airline, Retail, Telecom). Each cell reports $\mathrm{mean}@4$ accuracy (\%) along with the standard error of the mean across prompts; domain averages and overall averages weight each constituent dataset (and each domain) equally, with standard errors propagated accordingly.

\begin{table}[H]
 \centering
 \caption{Per-dataset results in the mixed-domain RL setting (one model trained jointly on all three domains). Accuracy (\%) is $\mathrm{mean}@4 \pm$ standard error of the mean across prompts; best accuracy per column is in \textbf{bold}. Averages weight each dataset (and, overall, each domain) equally.}
 \label{tab:mix-rl-results-full}
 \resizebox{\textwidth}{!}{%
 \begin{tabular}{l cc >{\columncolor{cRowAvg}}c ccccccc >{\columncolor{cRowAvg}}c cccc >{\columncolor{cRowAvg}}c >{\columncolor{cRowAvg}}c}
 \toprule
 & \multicolumn{3}{c}{\textbf{Instruction Following}}
 & \multicolumn{8}{c}{\textbf{Tool-based Search}}
 & \multicolumn{5}{c}{\textbf{Agentic Tool Call ($\tau^2$)}}
 & \\
 \cmidrule(lr){2-4} \cmidrule(lr){5-12} \cmidrule(lr){13-17}
 \textbf{Method}
 & Nemotron-IF & IFBench & \textbf{Avg}
 & NQ & Triv & Pop & Hotp & 2Wk & MuS & Bam & \textbf{Avg}
 & AReaL-$\tau^2$ & Airline & Retail & Telecom & \textbf{Avg}
 & \textbf{Overall} \\
 \midrule
 Qwen3-8B (Thinking)
   & \res{37.5}[1.9] & \res{30.9}[2.3] & \davg
   & \res{26.2}[3.6] & \res{56.6}[3.9] & \res{22.7}[3.3] & \res{29.9}[3.3] & \res{23.4}[2.9] & \res{9.6}[2.1] & \res{41.4}[3.8] & \davg
   & \res{32.8}[3.9] & \res{29.0}[4.9] & \res{22.1}[3.0] & \res{11.6}[1.9] & \davg
   & \ravg \\
 \midrule
 \multicolumn{18}{l}{\textit{Baselines}} \\
 GRPO
   & \res{44.3}[1.9] & \res{36.1}[2.4] & \davg
   & \res{35.7}[3.8] & \res{62.3}[3.9] & \res{31.6}[3.9] & \res{40.8}[3.7] & \res{31.2}[3.3] & \res{13.5}[2.6] & \res{44.2}[4.1] & \davg
   & \res{39.5}[4.1] & \res{33.0}[5.2] & \res{32.2}[3.5] & \res{14.9}[2.4] & \davg
   & \ravg \\
 OPD
   & \res{45.1}[2.0] & \res{35.7}[2.3] & \davg
   & \res{36.7}[3.8] & \res{62.5}[3.9] & \res{29.9}[3.7] & \textbf{\res{42.8}[3.7]} & \res{30.5}[3.2] & \res{13.9}[2.7] & \res{45.8}[4.0] & \davg
   & \res{40.2}[3.9] & \res{32.5}[4.6] & \res{27.4}[3.3] & \res{18.4}[2.8] & \davg
   & \ravg \\
 MOPD
   & \res{45.4}[2.0] & \res{34.2}[2.3] & \davg
   & \res{31.4}[3.7] & \res{62.7}[3.8] & \res{30.5}[3.7] & \res{39.6}[3.8] & \res{32.4}[3.3] & \res{14.3}[2.7] & \res{42.8}[3.9] & \davg
   & \res{43.2}[4.0] & \res{39.0}[5.4] & \res{38.4}[3.7] & \res{17.8}[2.6] & \davg
   & \ravg \\
 SDPO
   & \res{42.6}[1.9] & \res{35.6}[2.2] & \davg
   & \res{28.7}[3.7] & \res{41.0}[4.1] & \res{17.2}[3.1] & \res{18.0}[3.0] & \res{27.5}[3.6] & \res{6.4}[1.9] & \res{25.6}[3.4] & \davg
   & \res{37.0}[3.9] & \res{29.5}[4.6] & \res{24.8}[3.1] & \res{13.2}[2.1] & \davg
   & \ravg \\
 SAF-OPD
   & \res{45.0}[2.0] & \res{35.0}[2.2] & \davg
   & \res{36.9}[4.0] & \res{61.7}[3.9] & \res{27.9}[3.6] & \res{41.2}[3.9] & \textbf{\res{36.9}[3.4]} & \textbf{\res{14.5}[2.8]} & \res{45.8}[4.0] & \textbf{\davg}
   & \textbf{\res{49.0}[4.1]} & \res{36.0}[4.5] & \res{35.3}[3.6] & \res{18.0}[2.8] & \davg
   & \ravg \\
 RLSD
   & \res{43.4}[1.9] & \res{38.6}[2.3] & \davg
   & \textbf{\res{39.1}[4.0]} & \res{62.1}[3.9] & \res{29.9}[3.6] & \res{35.2}[3.5] & \res{36.5}[3.6] & \res{11.7}[2.5] & \res{42.6}[4.0] & \davg
   & \res{33.0}[3.8] & \res{29.0}[3.9] & \res{30.3}[3.3] & \res{16.4}[2.5] & \davg
   & \ravg \\
 SDAR
   & \res{43.4}[2.0] & \res{33.8}[2.3] & \davg
   & \res{35.0}[3.8] & \textbf{\res{64.6}[3.8]} & \res{29.7}[3.7] & \res{38.9}[3.7] & \res{33.0}[3.1] & \res{11.3}[2.4] & \textbf{\res{48.2}[3.9]} & \davg
   & \res{46.2}[4.1] & \res{44.0}[5.3] & \res{34.9}[3.8] & \res{17.8}[2.6] & \davg
   & \ravg \\
 \midrule
 \multicolumn{18}{l}{\textit{Ours}} \\
  OPD advantage
    & \res{46.2}[2.0] & \res{36.2}[2.3] & \davg
    & \res{35.9}[3.8] & \res{62.3}[3.9] & \res{28.1}[3.6] & \res{39.3}[3.7] & \res{28.5}[3.2] & \res{13.3}[2.6] & \res{44.8}[4.1] & \davg
    & \res{40.5}[4.2] & \res{35.0}[5.2] & \res{28.7}[3.3] & \res{15.8}[2.4] & \davg
    & \ravg \\
 MOPD advantage
   & \res{44.9}[2.0] & \res{35.8}[2.3] & \davg
   & \res{32.6}[3.9] & \res{63.1}[3.9] & \res{28.9}[3.5] & \res{38.3}[3.8] & \res{33.0}[3.3] & \res{12.9}[2.6] & \res{44.0}[4.0] & \davg
   & \res{43.8}[4.0] & \res{36.0}[5.1] & \res{37.5}[3.6] & \res{17.1}[2.7] & \davg
   & \ravg \\
 \rowcolor{cRowOurs} OPHD (D)
   & \res{42.0}[1.9] & \res{35.2}[2.3] & \davg
   & \res{35.7}[4.0] & \res{62.5}[3.9] & \res{26.2}[3.6] & \res{39.3}[3.8] & \res{32.8}[3.3] & \res{11.7}[2.5] & \res{43.6}[4.0] & \davg
   & \res{47.8}[4.1] & \textbf{\res{45.5}[5.7]} & \res{34.2}[3.5] & \textbf{\res{23.9}[3.2]} & \davg
   & \ravg \\
 \rowcolor{cRowOurs} OPHD (V+D)
   & \res{43.2}[2.0] & \res{33.6}[2.2] & \davg
   & \res{36.5}[3.8] & \res{62.3}[4.0] & \textbf{\res{32.6}[3.6]} & \res{38.1}[3.8] & \res{36.7}[3.5] & \res{13.3}[2.7] & \res{44.8}[4.0] & \textbf{\davg}
   & \res{46.0}[4.0] & \textbf{\res{45.5}[5.5]} & \textbf{\res{39.5}[3.7]} & \res{22.4}[2.8] & \textbf{\davg}
   & \ravg \\
 \rowcolor{cRowOurs} MOPHD (D)
   & \textbf{\res{48.8}[2.0]} & \textbf{\res{40.4}[2.3]} & \textbf{\davg}
   & \res{35.4}[3.8] & \res{63.9}[3.8] & \res{32.2}[3.6] & \res{38.7}[3.6] & \res{30.1}[3.2] & \res{13.7}[2.5] & \res{45.2}[4.1] & \davg
   & \res{48.8}[4.2] & \res{39.5}[5.2] & \res{33.3}[3.6] & \res{18.6}[2.7] & \davg
   & \textbf{\ravg} \\
 \bottomrule
 \end{tabular}%
 }
\end{table}

\clearpage
\section{Hyperparameters}
\label{app:hyperparameters}
\enlargethispage{0.8\baselineskip}
\vspace{-4pt}

Table~\ref{tab:hyperparameters} summarizes the shared training, optimization, and evaluation hyperparameters used across all experiments (Mix RL runs for 2 epochs / 186 steps and is validated every 20 steps through step 180; ATC runs 2 epochs due to fewer training tasks), and Table~\ref{tab:learning-rates} lists the per-method student learning rates. Unless noted otherwise, all methods share identical settings. Hyperparameters for ATC ($\tau^2$) follow the configuration recommended by \citet{tau2areal}. The ``seq-mean-token-mean'' and ``token-mean'' loss aggregations correspond to the standard implementations in \texttt{verl} \citep{verl}, as defined in Eq.~\ref{eq:loss-agg}.

For external distillation and self-distillation baselines, we adopt the method-specific hyperparameters recommended by their respective papers:
\begin{itemize}[nosep, leftmargin=*]
    \item \textbf{SDPO} \citep{sdpo}: $\alpha = 0.5$.
    \item \textbf{SAF-OPD} \citep{safopd}: top-$k$ $20\%$, compression $c = 0.1$, $100$ warm-up steps, warm-up KL drop $0.2$, annealing enabled.
    \item \textbf{RLSD} \citep{rlsd}: $\lambda$ annealed linearly from $0.5$ to $0$ over $50$ steps, weight clip $0.2$, teacher synced every $10$ steps.
    \item \textbf{SDAR} \citep{sdar}: coefficient $0.01$, $\beta = 5.0$.
\end{itemize}

\begin{table}[!htbp]
\vspace{-4pt}
\centering
\caption{Training and evaluation hyperparameters. Unless stated, settings are shared across all methods. Mix: joint IF + Search + ATC training; IF, Search, and ATC: single-domain training.}
\label{tab:hyperparameters}
\footnotesize
\setlength{\tabcolsep}{5pt}
\renewcommand{\arraystretch}{0.88}
\begin{tabular}{l cccc}
\toprule
& \textbf{Mix} & \textbf{IF} & \textbf{Search} & \textbf{ATC ($\tau^2$)} \\
\midrule
\multicolumn{5}{l}{\textit{Model and hardware}} \\
Base model & \multicolumn{4}{c}{Qwen3-8B (thinking mode)} \\
Hardware & \multicolumn{4}{c}{1 node, 8$\times$ NVIDIA B200} \\
\midrule
\multicolumn{5}{l}{\textit{Optimization}} \\
Optimizer & \multicolumn{4}{c}{AdamW, constant LR, no warm-up, grad.\ clip 1.0} \\
Weight decay & 0.01 & 0.01 & 0.01 & 0.017 \\
Epochs (steps) & 2 (186) & 1 (53) & 1 (91) & 2 (62) \\
Prompts per step $\times$ rollouts & \multicolumn{4}{c}{$32 \times 8$} \\
PPO mini-batch / epochs & \multicolumn{4}{c}{32 / 1 (fully on-policy)} \\
PPO clip $\epsilon_{\mathrm{low}}$ / $\epsilon_{\mathrm{high}}$ & 0.2 / 0.28 & 0.2 / 0.28 & 0.2 / 0.28 & 0.4 / 0.4 \\
Loss aggregation & seq-mean-token-mean & token-mean & token-mean & token-mean \\
KL penalty & \multicolumn{4}{c}{none (SDAR: KL loss 0.001, entropy 0.001)} \\
\midrule
\multicolumn{5}{l}{\textit{Generation}} \\
Max prompt length & 8{,}192 & 2{,}048 & 2{,}048 & 8{,}192 \\
Max response length (incl.\ thinking) & 24{,}576 & 16{,}384 & 16{,}384 & 24{,}576 \\
Training sampling (temp.\ / top-$p$) & \multicolumn{4}{c}{1.0 / 1.0} \\
Validation sampling (temp.\ / top-$p$) & 0.6 / 0.95 & 0.6 / 0.95 & 0.6 / 0.95 & 0.6 / 1.0 \\
Validation samples per prompt & \multicolumn{4}{c}{4} \\
\midrule
\multicolumn{5}{l}{\textit{OPHD / MOPHD}} \\
Teacher window $L$ & \multicolumn{4}{c}{8 (MOPHD: 8 per domain teacher)} \\
Shaping clip $C$ & \multicolumn{4}{c}{0.005} \\
\bottomrule
\end{tabular}
\vspace{-4pt}
\end{table}

\begin{table}[!htbp]
\vspace{-4pt}
\centering
\caption{Student learning rates across training settings. Methods that train an online teacher (OPHD, MOPHD) use a teacher learning rate of $10^{-5}$ throughout. $^{*}$GRPO, OPD, MOPD, SDPO, SAF-OPD, RLSD, and SDAR.}
\label{tab:learning-rates}
\footnotesize
\setlength{\tabcolsep}{6pt}
\renewcommand{\arraystretch}{0.88}
\begin{tabular}{l cccc}
\toprule
\textbf{Method} & \textbf{Mix} & \textbf{IF} & \textbf{Search} & \textbf{ATC} \\
\midrule
Baselines$^{*}$ & $1 \times 10^{-5}$ & $1 \times 10^{-5}$ & $1 \times 10^{-5}$ & $1 \times 10^{-5}$ \\
OPD / MOPD adv. & $1 \times 10^{-5}$ & $1 \times 10^{-5}$ & $1 \times 10^{-5}$ & $1 \times 10^{-5}$ \\
\rowcolor{cRowOurs} OPHD (D)        & $1 \times 10^{-5}$ & $1 \times 10^{-5}$ & $1 \times 10^{-5}$ & $1 \times 10^{-5}$ \\
\rowcolor{cRowOurs} OPHD (V+D)      & $3 \times 10^{-5}$ & $5 \times 10^{-5}$ & $5 \times 10^{-5}$ & $2 \times 10^{-5}$ \\
\rowcolor{cRowOurs} MOPHD (D)       & $3 \times 10^{-5}$ & N/A  & N/A  & N/A  \\
\bottomrule
\end{tabular}
\end{table}

\clearpage
\section{Qualitative Examples of Token-Level Credit Assignment}
\label{app:token-credit}
\enlargethispage{0.8\baselineskip}
\vspace{-4pt}

While GRPO broadcasts one scalar advantage $A_i$ across all tokens in rollout $i$, our methods compute per-token hindsight $D_{i,t}$ from $\psi_{i,t}$ (Eq.~\ref{eq:psi}): MOPHD (D) trains on $D_{i,t}$ alone, while OPHD (V+D) trains on $A^{\text{vershape}}_{i,t} = A_i + |A_i|\,D_{i,t}$ (abbreviated $\hat{A}_{i,t}$; Eq.~\ref{eq:stud-adv}). Figure~\ref{fig:token-credit} compares these per-token advantages against GRPO's flat $A_i$ on paired passing ($R{=}1$) and failing ($R{=}0$) rollouts from the Mix RL training logs (tool calls and final answers only; thinking traces omitted).

\vspace{-3pt}
\paragraph{Credit is sparse and leaves routine actions untouched.}
Most action tokens receive near-zero teacher credit ($|D_{i,t}| < 10^{-3}$): $98.2\%$ (MOPHD) and $97.7\%$ (OPHD) of $\tau^2$ tool-call tokens, and $79.8\%$ and $79.0\%$ of Search tool-call tokens. Shared routine lookups (e.g., \texttt{get\_reservation\_details} and flight numbers) receive opposing GRPO signs ($A_i > 0$ vs.\ $A_i < 0$) across paired rollouts, whereas MOPHD leaves them unshaded and OPHD keeps them near $A_i$.

\vspace{-3pt}
\paragraph{When credit fires, it isolates the decisive token.}
Non-zero hindsight credit concentrates sharply where paired rollouts diverge:
\begin{itemize}[nosep, leftmargin=*]
    \item \emph{Escalation instead of compensation} (a1). MOPHD (D) assigns $D_{i,t} = -1$ directly to \texttt{transfer} when the agent escalates instead of compensating the user.
    \item \emph{Policy violation} (b1). OPHD (V+D) assigns $D_{i,t} = -1$ to \texttt{cancel} outside the 24-hour window (doubling the penalty to $\hat{A}_{i,t} \approx 2A_i$), while boosting the flight check and proper escalation in the passing rollout.
    \item \emph{Wrong final answer} (a2, b2). Both methods assign $D_{i,t} = +1$ to the first token of the right answer and $-1$ to the wrong one, while GRPO spreads equal credit over near-identical preceding tool calls.
\end{itemize}

\begin{figure}[!htbp]
\vspace{-6pt}
\centering
\setlength{\fboxsep}{2.5pt}
\setlength{\fboxrule}{0.45pt}
\begin{subfigure}[t]{0.488\textwidth}
\centering
\caption{GRPO vs.\ MOPHD (D).}
\label{fig:token-credit-mophd}
\vspace{1pt}
\fbox{\parbox{\dimexpr\linewidth-2\fboxsep-2\fboxrule\relax}{\scriptsize
  \textbf{(a1) $\tau^2$ airline: same lookups, different decision}\\[1pt]
  {\color{black!62}\tiny User (Gold member): my SFO-LAX flight on May 11 was cancelled and the May 15 return is delayed. Explain why, and I'd like compensation.}\\[2pt]
  \setlength{\tabcolsep}{2pt}\renewcommand{\arraystretch}{1.02}%
  \begin{tabular}{@{}c l@{}}
  {\tiny GRPO $A_i$} & {\tiny Agent action, colored by MOPHD $D_{i,t}$} \\
  \hline
  \multicolumn{2}{@{}l@{}}{\tiny\textit{Rollout 1: compensates the user (task passed, $R{=}1$)}} \\
  \cellcolor{tcG4}{\tiny$+2.48$} & \texttt{\tiny get\_reservation\_details(GCZ58I)} \\
  \cellcolor{tcG4}{\tiny$+2.48$} & \texttt{\tiny get\_flight\_status(HAT273, 2024-05-11)} \\
  \cellcolor{tcG4}{\tiny$+2.48$} & \texttt{\tiny get\_flight\_status(HAT249, 2024-05-15)} \\
  \cellcolor{tcG4}{\tiny$+2.48$} & \texttt{\tiny send\_certificate(lucas\_sanchez\_1853, 300)} \\
  \hline
  \multicolumn{2}{@{}l@{}}{\tiny\textit{Rollout 2: escalates to a human agent (task failed, $R{=}0$)}} \\
  \cellcolor{tcR1}{\tiny$-0.35$} & {\tiny\texttt{get\_reservation\_details(}\tk{tcR1}{GC}\texttt{Z58I)}} \\
  \cellcolor{tcR1}{\tiny$-0.35$} & \texttt{\tiny get\_flight\_status(HAT249, 2024-05-15)} \\
  \cellcolor{tcR1}{\tiny$-0.35$} & {\tiny\tk{tcR3}{transfer}\texttt{\_to\_human}\tk{tcG1}{\_agents}\texttt{(summary=}{\color{black!45}\texttt{...}}\texttt{)}} \\
  \hline
  \end{tabular}%
}}\\[2.5pt]
\fbox{\parbox{\dimexpr\linewidth-2\fboxsep-2\fboxrule\relax}{\scriptsize
  \textbf{(a2) Search: same question, different answer}\\[1pt]
  {\color{black!62}\tiny Q: What is the nationality of the company that designed the King Khalid International Airport? (gold: American)}\\[2pt]
  \setlength{\tabcolsep}{2pt}\renewcommand{\arraystretch}{1.02}%
  \begin{tabular}{@{}c l@{}}
  {\tiny GRPO $A_i$} & {\tiny Agent action, colored by MOPHD $D_{i,t}$} \\
  \hline
  \multicolumn{2}{@{}l@{}}{\tiny\textit{Rollout 1: answers ``American'' ($R{=}1$)}} \\
  \cellcolor{tcG2}{\tiny$+0.54$} & {\tiny\texttt{search(query\_list=}{\color{black!45}\texttt{...}}\texttt{)}} \\
  \cellcolor{tcG2}{\tiny$+0.54$} & {\tiny\texttt{answer: }\tk{tcG4}{American}} \\
  \hline
  \multicolumn{2}{@{}l@{}}{\tiny\textit{Rollout 2: answers ``United States'' ($R{=}0$)}} \\
  \cellcolor{tcR3}{\tiny$-1.62$} & {\tiny\texttt{search(query\_list=}{\color{black!45}\texttt{...}}\texttt{)}} \\
  \cellcolor{tcR3}{\tiny$-1.62$} & {\tiny\texttt{answer: }\tk{tcR3}{United}\texttt{ States}} \\
  \hline
  \end{tabular}%
}}
\end{subfigure}\hfill
\begin{subfigure}[t]{0.488\textwidth}
\centering
\caption{GRPO vs.\ OPHD (V+D).}
\label{fig:token-credit-ophd}
\vspace{1pt}
\fbox{\parbox{\dimexpr\linewidth-2\fboxsep-2\fboxrule\relax}{\scriptsize
  \textbf{(b1) $\tau^2$ airline: late cancellation request}\\[1pt]
  {\color{black!62}\tiny User: I need to cancel reservation 7SIK3K. I booked it about a day ago (May 14, 11:18 AM) and can no longer travel.}\\[2pt]
  \setlength{\tabcolsep}{2pt}\renewcommand{\arraystretch}{1.02}%
  \begin{tabular}{@{}c l@{}}
  {\tiny GRPO $A_i$} & {\tiny Agent action, colored by OPHD (V+D) $\hat{A}_{i,t}$} \\
  \hline
  \multicolumn{2}{@{}l@{}}{\tiny\textit{Rollout 1: checks the flight, then escalates ($R{=}1$)}} \\
  \cellcolor{tcG2}{\tiny$+0.94$} & {\tiny\tk{tcG2}{get\_reservation\_details}\texttt{(}\tk{tcG2}{7SIK3K}\texttt{)}} \\
  \cellcolor{tcG2}{\tiny$+0.94$} & {\tiny\tk{tcG4}{get}\tk{tcG2}{\_flight\_status}\texttt{(}\tk{tcG2}{HAT184}\texttt{, }\tk{tcG2}{2024-05-19}\texttt{)}} \\
  \cellcolor{tcG2}{\tiny$+0.94$} & {\tiny\tk{tcG3}{transfer}\tk{tcG2}{\_to\_human\_agents}\texttt{(summary=}{\color{black!45}\texttt{...}}\texttt{)}} \\
  \hline
  \multicolumn{2}{@{}l@{}}{\tiny\textit{Rollout 2: cancels the reservation ($R{=}0$)}} \\
  \cellcolor{tcR2}{\tiny$-0.94$} & {\tiny\tk{tcR2}{get\_reservation\_details}\texttt{(}\tk{tcR2}{7SIK3K}\texttt{)}} \\
  \cellcolor{tcR2}{\tiny$-0.94$} & {\tiny\tk{tcR3}{cancel}\tk{tcR2}{\_reservation}\texttt{(}\tk{tcR2}{7SIK3K}\texttt{)}} \\
  \hline
  \end{tabular}%
}}\\[2.5pt]
\fbox{\parbox{\dimexpr\linewidth-2\fboxsep-2\fboxrule\relax}{\scriptsize
  \textbf{(b2) Search: same question, different answer}\\[1pt]
  {\color{black!62}\tiny Q: Lauri Markkanen is the brother of the footballer who plays what position? (gold: striker)}\\[2pt]
  \setlength{\tabcolsep}{2pt}\renewcommand{\arraystretch}{1.02}%
  \begin{tabular}{@{}c l@{}}
  {\tiny GRPO $A_i$} & {\tiny Agent action, colored by OPHD (V+D) $\hat{A}_{i,t}$} \\
  \hline
  \multicolumn{2}{@{}l@{}}{\tiny\textit{Rollout 1: answers ``striker'' ($R{=}1$)}} \\
  \cellcolor{tcG2}{\tiny$+0.94$} & {\tiny\tk{tcG2}{search}\texttt{(query\_list=}{\color{black!45}\texttt{...}}\texttt{)}} \\
  \cellcolor{tcG2}{\tiny$+0.94$} & {\tiny\tk{tcG2}{search}\texttt{(query\_list=}{\color{black!45}\texttt{...}}\texttt{)}} \\
  \cellcolor{tcG2}{\tiny$+0.94$} & {\tiny\texttt{answer: }\tk{tcG4}{striker}} \\
  \hline
  \multicolumn{2}{@{}l@{}}{\tiny\textit{Rollout 2: answers ``Defender'' ($R{=}0$)}} \\
  \cellcolor{tcR2}{\tiny$-0.94$} & {\tiny\tk{tcR2}{search}\texttt{(query\_list=}{\color{black!45}\texttt{...}}\texttt{)}} \\
  \cellcolor{tcR2}{\tiny$-0.94$} & {\tiny\texttt{answer: }\tk{tcR3}{Defender}} \\
  \hline
  \end{tabular}%
}}
\end{subfigure}
\vspace{-2pt}
\caption{Token-level credit of GRPO, MOPHD (D), and OPHD (V+D) on paired passing ($R{=}1$) and failing ($R{=}0$) Mix RL rollouts (tool calls and final answers; reasoning omitted, free-text elided as gray \texttt{...}). Left column: constant GRPO $A_i$. Shaded text: per-token advantage $D_{i,t}$ in (a) and $\hat{A}_{i,t} = A_i + |A_i|\,D_{i,t}$ in (b) (green positive, red negative, deeper shade larger magnitude, unshaded zero). Each panel shares a color scale saturating at $|\cdot|=1$ in (a) and $|\cdot|=2$ in (b).}
\label{fig:token-credit}
\end{figure}

\end{document}